\documentclass[10pt,twocolumn,letterpaper]{article}

\usepackage[pagenumbers]{cvpr} 

\renewcommand{\paragraph}[1]{\vspace{0.5em}\noindent\textbf{#1.}}

\newcommand{\captiongap}{4pt}  
\newcommand{\floatgap}{10pt}   
\newcommand{\compactfloats}{%
  \captionsetup[table]{position=top,skip=\captiongap}%
  \setlength{\textfloatsep}{\floatgap plus 2pt minus 2pt}%
  \setlength{\dbltextfloatsep}{\floatgap plus 2pt minus 2pt}%
  \setlength{\intextsep}{\floatgap plus 2pt minus 2pt}%
  \setlength{\floatsep}{8pt plus 2pt minus 2pt}%
  \setlength{\dblfloatsep}{8pt plus 2pt minus 2pt}%
}

\RequirePackage{xparse}
\usepackage{soul}
\soulregister\cref7
\soulregister\pidm0

\RequirePackage[T1]{fontenc}    
\RequirePackage{multirow}
\RequirePackage{colortbl}       
\RequirePackage{tabularx}       
\RequirePackage{pifont}         
\RequirePackage{algorithm}
\RequirePackage{algpseudocode}
\algrenewcommand{\algorithmiccomment}[1]{\hfill\textcolor{gray}{$\triangleright$ #1}}  
\RequirePackage{bm}             

\input{math_commands}           

\NewDocumentEnvironment{keywords}{b}{%
  \par
  {\small\noindent\textbf{Keywords:} #1\unskip.\par}%
  \vskip 0.5em
}{}

\xspaceaddexceptions{\, $}  
\definecolor{tbdyellow}{HTML}{E6A100}
\definecolor{themeblue}{HTML}{2A78D6}
\definecolor{themegreen}{HTML}{2F7F74}
\definecolor{themeorange}{HTML}{C84830}
\definecolor{oursbg}{HTML}{E7F0FB}
\definecolor{themegrey}{HTML}{5F6673}
\definecolor{methD}{HTML}{D98A1C}  
\definecolor{methP}{HTML}{7F2A1B}  

\newcommand{\ourmethod}{SPARK\xspace} 
\newcommand{\ourdecoder}{SPARK-D\xspace} 
\newcommand{\gain}[1]{\textbf{+#1}\xspace} 
\newcommand{\ourprefix}{SPARK-P\xspace} 
\newcommand{\ourboth}{SPARK-PD\xspace} 

\newcommand{\chunk}{\mA_t}
\newcommand{\pchunk}{\tilde\mA_t}
\newcommand{\hchunk}{\hat\mA_t}
\newcommand{\fut}{\vo_{t+H}}
\newcommand{\imag}{\tilde\vo_{t+H}}
\newcommand{\zact}{\hat\vz_0^{a}}
\newcommand{\zfut}{\hat\vz_0^{o}}
\newcommand{\tokdec}{\mathcal{G}}
\newcommand{\Tbase}{\mathcal{T}_0}
\newcommand{\Told}{\mathcal{T}_{<k}}
\newcommand{\data}[1]{\mathcal{D}_{#1}}
\newcommand{\replay}{\hat{\mathcal{R}}_{<k}}

\newcommand{\heldout}[1]{\mathcal{O}_{#1}}
\newcommand{\trunk}{f_{\vpsi}}
\newcommand{\trunkstar}{f_{\vpsi^\star}}
\newcommand{\head}[1]{h_{\vomega_{#1}}}
\newcommand{\avg}[1]{\bar\vtheta_{#1}}
\providecommand{\mP}{{\bm{P}}}
\newcommand{\err}[1]{e^{\mathrm{#1}}}

\RequirePackage{tikz}
\definecolor{themegreylight}{HTML}{D5D8DD}
\DeclareRobustCommand{\pact}{\tikz[baseline=0ex]\fill[themegreen, rounded corners=0.45pt] (0,0) rectangle (1.25ex,1.25ex);\xspace}  
\DeclareRobustCommand{\plat}{\tikz[baseline=0ex]\fill[themegrey, rounded corners=0.5pt] (0,0) -- (1.45ex,0) -- (0.725ex,1.3ex) -- cycle;\xspace}  
\DeclareRobustCommand{\platr}{\tikz[baseline=0ex]\filldraw[fill=themegreylight, draw=themegrey, line width=0.55pt, rounded corners=0.5pt] (0,0) -- (1.45ex,0) -- (0.725ex,1.3ex) -- cycle;\xspace}  
\DeclareRobustCommand{\pidm}{\tikz[baseline=0ex]\fill[themeblue] (0.65ex,0.65ex) circle (0.65ex);\xspace}  

\newcommand{\suppl}{\textbf{\textit{Suppl.}}\xspace}

\newcommand{\secImpl}{A.1\xspace} 
\newcommand{\secDiag}{B\xspace} 
\newcommand{\secTrunk}{B.3\xspace} 
\newcommand{\secSparkD}{C\xspace} 
\newcommand{\secControls}{C.2\xspace} 
\newcommand{\secPrefix}{D\xspace} 
\newcommand{\secCons}{E\xspace} 
\newcommand{\tabRepro}{S1\xspace} 
\newcommand{\tabForget}{S4\xspace} 
\newcommand{\tabNoreplay}{S6\xspace} 
\newcommand{\tabMattersFull}{S7\xspace} 
\newcommand{\tabControls}{S9\xspace} 

\newcommand{\draftcomment}[1]{\ifstrempty{#1}{}{\textcolor{themeorange}{\textit{ [#1]}}}}
\NewDocumentCommand{\fix}{m g}{{\sethlcolor{themeblue!30}\hl{#1}}\IfValueT{#2}{\draftcomment{#2}}}
\NewDocumentCommand{\note}{m g}{#1\IfValueT{#2}{\draftcomment{#2}}}

\definecolor{cvprblue}{rgb}{0.21,0.49,0.74}
\usepackage[pagebackref,breaklinks,colorlinks,allcolors=cvprblue]{hyperref}
\makeatletter\def\theHALG@line{\thealgorithm.\arabic{ALG@line}}\makeatother 

\def\confName{CVPR}
\def\confYear{2027}

\title{What Do Continual World Action Models Actually Forget?}

\author{
Vishal Thengane$^{1,2,3}$ \qquad
Bin Zhu$^{3}$ \qquad
Xilu Wang$^{1}$ \qquad
Yunpeng Li$^{4}$ \\
Son Lam Phung$^{2}$ \qquad
Abdesselam Bouzerdoum$^{2}$ \qquad
Xiatian Zhu$^{1, \dagger}$ \qquad
Shengfeng He$^{3, \dagger}$ \\[0.5em]
$^{1}$University of Surrey, UK \qquad
$^{2}$University of Wollongong, Australia \\
$^{3}$Singapore Management University, Singapore \qquad
$^{4}$King's College London, UK \\[0.5em]
$^{\dagger}$Corresponding author
}

\begin{document}
\maketitle
\begin{abstract}
  World Action Models (WAMs) jointly predict robot actions and imagined futures, enabling generative replay without storing demonstrations.
  Yet their ability to execute earlier tasks collapses during continual learning.
  Does this reflect erased knowledge, or impaired access to knowledge that remains?
  Across three LIBERO suites, we uncover a sharp asymmetry: native-action error grows by up to 35-fold, whereas an inverse dynamics model (IDM) decoding imagined futures degrades by at most 2.1-fold.
  Latent probing and controlled replay trace this gap to representation drift, noisy action supervision on drifting synthetic rollouts, and weak action-imagination coupling.
  Imagination is not inherently superior: behavioural cloning also retains skills on a frozen encoder, showing that a stable representation-readout interface is key to retention.
  We therefore introduce \ourmethod{} (\textbf{S}tabilising \textbf{P}olicy \textbf{A}ccess to \textbf{R}etained \textbf{K}nowledge) to stabilise both sides of this interface: \ourdecoder{} recovers actions from surviving imagined futures via a frozen IDM trunk, while \ourprefix{} freezes the WAM backbone and learns new skills through lightweight attention prefixes.
  Without storing demonstrations, native actions achieve only 9.6--37.0\% success after generative replay and raw IDM decoding reaches 55.2--59.4\%, whereas \ourdecoder{} attains 84.6--97.4\% and \ourprefix{} reaches 85.2--95.4\%.
  Early forgetting thus largely stems from broken readout access rather than knowledge erasure. More details at \url{https://vgthengane.github.io/clwams}.
\end{abstract}

\section{Introduction}
\label{sec:intro}
\begin{figure}[!t]
  \centering
  \includegraphics[width=\linewidth]{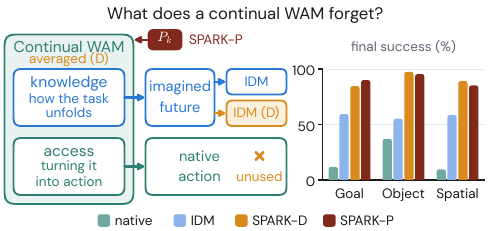}\vspace{-3mm}
  \caption{\textbf{Access vs.\ knowledge.} Final success after stage~4 on three LIBERO suites: the \textcolor{themegreen}{native action} of our ReGen~\citep{govind2026regen} reproduction collapses, while a \textcolor{themeblue}{plain IDM} trained only on real frames recovers more by decoding the model's imagined frames; \textcolor{methD}{\ourdecoder} and \textcolor{methP}{\ourprefix} retain most skills.}\vspace{-3mm}
  \label{fig:teaser}
\end{figure}
%

Robots deployed in open environments require visuomotor policies capable of executing diverse manipulation tasks~\citep{liu2023libero}.
Vision-language-action (VLA) models map camera observations directly to motor commands~\citep{brohan2023rt2,kim2024openvla,black2024pi0}, while World Action Models (WAMs) adapt pretrained video foundation models to co-generate action chunks and predictive visual futures~\citep{kim2026cosmospolicy,nvidia2025cosmos}.
Real-world autonomy, however, demands that these offline models evolve into continual learners that acquire new skills throughout extended deployment~\citep{thrun1995lifelong}.
Naive sequential fine-tuning causes a WAM to catastrophically forget these skills~\citep{mccloskey1989catastrophic,govind2026regen}.

Experience replay mitigates this forgetting, but storing past demonstrations conflicts with on-robot storage and privacy constraints~\citep{chaudhry2019tiny}.
Generative replay methods, such as ReGen~\citep{govind2026regen}, bypass storage by letting the WAM synthesise imagined rollouts of past tasks~\citep{shin2017continual,van2020brain}.
Yet, despite this rehearsal, closed-loop execution of earlier tasks still collapses.
This failure is asymmetric across the WAM's two outputs: concurrent work observes that video prediction outlasts action prediction under sequential fine-tuning~\citep{fang2026r2wam}, but does not test whether the surviving video can drive the robot or why the action fails.
Because task success alone cannot distinguish erased task knowledge from an inability to execute it, the root cause of this collapse remains ambiguous.
We therefore ask: \emph{does a continual WAM lose the task knowledge itself, or merely the ability to access it?}

To resolve this ambiguity, we read each continual WAM through three interfaces: the native action measures deployable \emph{access}, while an inverse dynamics model (IDM) on imagined frames measures underlying \emph{knowledge}, and latent probes test whether the drifting latents stay readable.
Averaged over three LIBERO suites, open-loop error of the native action on past tasks rises up to 35-fold, whereas the IDM reading imagined frames degrades by at most 2.1-fold (\cref{sec:forget}).
In closed loop, the native action of our ReGen reproduction falls to 9.6 to 37.0\,\% final success, whereas a plain IDM decoding the same model's imagined frames recovers 55.2 to 59.4\,\% (\cref{fig:teaser}).
Because this IDM is trained only on real frames, synthesis artefacts make it a conservative lower bound that genuinely reads the imagined future yet understates what the model still retains.
Tracking these same interfaces over time without replay reveals that forgetting operates on two distinct timescales: native access fails early in training, while IDM-decodable knowledge persists much longer before decaying.
We trace this early access failure to drifting latent representations, action supervision on synthetic replay observations, and a native action only weakly coupled to the imagined future (\cref{sec:forget}).

These findings initially suggest that predicting the future is what protects manipulation skills, implying that imagination-based policies are necessary for continual control.
Our investigation reveals otherwise: the imagined future likely aids retention because decoding into pixels shields the IDM from latent coordinate drift, not because physical control inherently requires imagination.
To test this, we evaluate a capacity-matched behaviour cloning policy restricted to the current frame.
Without any imagined future, this policy fails on the Goal base tasks its shared vision trunk was trained on (19\,\%), likely because the trunk memorises their trajectories, yet succeeds on them with a frozen generic ImageNet trunk (80\,\%).
This suggests that retention depends on a stable representation-readout interface rather than imagination itself (\cref{sec:forget,sec:matters}).

We introduce \ourmethod (\textbf{S}tabilising \textbf{P}olicy \textbf{A}ccess to \textbf{R}etained \textbf{K}nowledge), which applies this principle to each side of the interface: \ourdecoder, an external decoder of the imagined future, and \ourprefix, prefix tuning of a frozen WAM.
\ourdecoder isolates the readout side by bypassing the degraded native action and decoding the surviving imagined future through an IDM with a frozen visual trunk and a small head for each new skill.
Training this decoder to tolerate synthesis artefacts in the imagined frames recovers most of the lost access, while weight averaging of the WAM adds a smaller gain where the imagined future itself decays over long sequences.
Conversely, \ourprefix isolates the representation side by preventing backbone drift altogether: it freezes the pretrained WAM and learns a compact prefix for each new skill in every cross-attention block.
Optimising only these prefixes under the joint WAM objective acquires novel manipulation skills while leaving the frozen base model untouched to execute earlier tasks reliably.
Neither side of \ourmethod requires historical demonstration buffers or simulator interactions (\cref{sec:address}).

\emph{Our Contributions.}
\textbf{(i)} We disentangle continual WAM forgetting into lost task knowledge versus lost deployable access using native actions, latent probes and an imagined-frame IDM.
\textbf{(ii)} We show that access fails long before task knowledge fades, driven by representation drift, drifting replay supervision and weak action-imagination coupling.
\textbf{(iii)} We demonstrate that imagination itself is not protective: current-frame behaviour cloning retains its skills on a frozen generic trunk but not on a trunk that memorised them.
\textbf{(iv)} We validate interface stability with \ourmethod, which stabilises each side without stored data: on the readout side, \ourdecoder recovers access from imagined futures (84.6 to 97.4\,\% final success on three LIBERO suites vs.\ 9.6 to 37.0\,\% for our ReGen reproduction), while on the representation side, \ourprefix freezes the WAM to prevent drift entirely (85.2 to 95.4\,\% across all ten tasks).

\section{Related Work}
\label{sec:related}

\paragraph{World Action Models}
VLA models map observations and language to motor commands~\citep{brohan2023rt2,kim2024openvla,black2024pi0}, typically represented as chunks of future actions~\citep{zhao2023act,chi2023diffusionpolicy}.
WAMs additionally ground these commands in visual prediction by using a video foundation model to generate the action chunk and predicted future jointly~\citep{kim2026cosmospolicy,nvidia2025cosmos}.
Earlier visual planners instead generate a future before recovering the action through an inverse dynamics model or goal-conditioned policy~\citep{du2023unipi,ko2024avdc,black2024susie}, while other policies learn from predictive representations~\citep{wu2024gr1,tian2025seer,hu2025vpp}.
These approaches all assume a fixed task set.
We depart from evaluating the action output alone: the WAM's two outputs, together with an external IDM, provide separate windows onto what a continually trained model can execute and what it still knows.

\paragraph{Continual Robot Learning}
Robots that acquire skills sequentially forget earlier ones~\citep{mccloskey1989catastrophic,thrun1995lifelong,liu2023libero}.
Existing remedies regularise model weights~\citep{kirkpatrick2017ewc}, replay stored data or latent features~\citep{chaudhry2019tiny,yu2026latentreplay}, distil earlier policies~\citep{roy2025m2distill}, or introduce modules such as adapters~\citep{liu2024tail,romer2026clare} and skill libraries~\citep{wan2024lotus,lee2024iscil}.
Generative replay removes the need to store data by rehearsing synthesised samples~\citep{shin2017continual,van2020brain}, and robot learning applies it to synthesised trajectories~\citep{gao2021cril,yue2024tdgr}.
ReGen~\citep{govind2026regen} extends this strategy to WAMs, while the concurrent R$^2$-WAM~\citep{fang2026r2wam} filters replayed episodes and also observes that video prediction outlasts predicted action under sequential fine-tuning.
For pretrained VLAs, \citet{liu2026pretrained} find little forgetting with small real replay buffers, localise the remaining loss to the vision-language backbone, and recover it with a few fine-tuning steps.
These studies measure forgetting via the deployed policy.
Our question is complementary: which WAM outputs have lost task knowledge, which have merely lost access, and what produces the gap?

\paragraph{Representation Drift and Parameter Isolation}
Image-classification studies use linear probes to show that continually trained representations can retain more than the final classifier reveals~\citep{davari2022probing}, while feature drift can move those representations beyond the reach of a fixed classifier~\citep{yu2020sdc}.
We extend this representation-readout distinction to a generative policy, where decoding the imagined frame provides a pixel-space interface insulated from latent coordinate drift (\ourdecoder).
Parameter-isolation methods prevent such drift directly: prompt-based continual learning freezes a pretrained backbone and represents each task with learnt tokens~\citep{wang2022l2p,wang2022dualprompt,smith2023coda} following prefix tuning~\citep{li2021prefix}, while low-rank adapters~\citep{hu2022lora} and weight averaging~\citep{kozal2024clewi,wortsman2022wiseft,yadav2026retain} similarly limit interference.
Rather than proposing a new prompting architecture, \ourprefix adapts prefix tuning to closed-loop video-action generation to test whether freezing the backbone prevents the access failure of \cref{sec:forget}.

\section{Forgetting in Continual WAMs}
\label{sec:setup}
\begin{figure*}[!t]
  \centering
  \includegraphics[width=\linewidth]{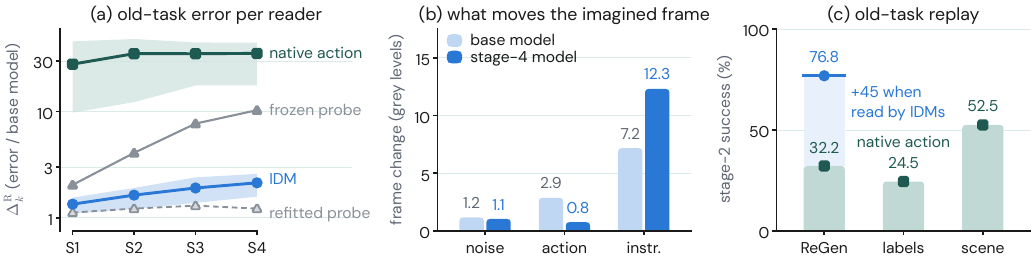}\vspace{-3mm}
  \caption{\textbf{Diagnosis overview.}
  \textbf{(a)} Old-task error relative to the base model under ReGen-style replay (log scale); native action and IDM give the mean over three LIBERO suites with the range shaded; probes and panels (b, c) use LIBERO-Goal.
  \textbf{(b)} Change of the imagined frame (grey levels) under noise, action or instruction perturbation, base vs.\ stage~4.
  \textbf{(c)} Stage-2 native success \pact under ReGen-style replay, IDM-relabelled actions and rollouts seeded from each old task's real first frame; shading marks the gain of reading with IDMs \pidm.}\vspace{-5mm}
  \label{fig:diag}
\end{figure*}

A continual WAM that fails an earlier task has either erased the underlying knowledge or lost deployable access to it.
To investigate this, we set up the problem (\cref{sec:prelims}), separate the two via native actions, latent probes and an imagined-frame IDM (\cref{sec:probes}), trace why access collapses first (\cref{sec:forget}), and ask whether retention needs imagination or only a stable representation-readout interface (\cref{sec:matters}).

\subsection{Preliminaries}
\label{sec:prelims}

\paragraph{World Action Models}
An action-conditioned world model predicts the future observation induced by an action chunk $\chunk = [\va_t, \dots, \va_{t+H-1}]$ from an observation $\vo_t$ of $n$ camera views and proprioception $\vq_t$~\citep{ha2018worldmodels,hafner2020dreamer,wu2022daydreamer,yang2024unisim,bruce2024genie,nvidia2025cosmos}, whereas video-generation policies synthesise a language-conditioned future and require an external inverse dynamics model (IDM) to turn it into motor commands~\citep{du2023unipi,ko2024avdc}.
World Action Models (WAMs) instead co-generate both~\citep{kim2026cosmospolicy}: given $\vo_t$ and instruction $l$, a latent diffusion WAM jointly samples an action chunk, an imagined future frame, and a future state value,
\begin{equation}
  (\pchunk,\, \imag,\, \tilde v_{t+H}) \sim \pi_\vtheta(\,\cdot \mid \vo_t, l\,).
  \label{eq:wam}
\end{equation}
A shared backbone denoises the action latent $\zact$ and the future latent $\zfut$ in parallel; $\pchunk$ is read from $\zact$, whereas $\imag = \tokdec(\zfut)$ is rendered by the frozen decoder $\tokdec$ of a pretrained video tokeniser, leaving no explicit constraint that the action and the imagined future agree.

\paragraph{Continual Training with Generative Replay}
Training proceeds in stages: the base stage $k = 0$ learns an initial set of tasks $\Tbase$, and each continual stage $k \ge 1$ adds one new task with demonstrations $\data{k}$.
Under data-free continual learning, demonstrations of the earlier tasks $\Told$ cannot be stored, so stage $k$ starts from $\vtheta_{k-1}$ and obtains $\vtheta_k$ by minimising the joint denoising objective $\E_{\vx \sim \data{k} \cup \replay} [\Ls(\vtheta; \vx)]$ over samples $\vx = (\vo_t, l, \chunk, \fut)$ drawn from $\data{k}$ and from rehearsal data $\replay$ synthesised for $\Told$.
ReGen~\citep{govind2026regen} populates $\replay$ with rollouts of $\pi_{\vtheta_{k-1}}$: for each past instruction $l_j$, the model is queried autoregressively every $H$ steps from a real initial observation $\vo_0 \in \data{k}$, feeding each imagined frame $\imag$ forward as the next observation.
Past skills are thus rehearsed solely on synthetic observations, with the model's own predicted actions as targets.

\subsection{Knowledge vs. Access Readouts}
\label{sec:probes}

We define \emph{knowledge} as task information decodable from the model's representations and \emph{access} as its deployable expression through the native policy output.
At stage $k$, we interrogate $\vtheta_k$ via three readout families:
\begin{align}
  \text{\pact Native action:}\quad & \hat\mA^{\mathrm{act}}_k = \pchunk, \label{eq:route_act} \\
  \text{\plat Latent probe:}\quad & \hat\mA^{\mathrm{lat}}_k = r\bigl(\phi_k(\vo_t)\bigr), \label{eq:route_lat} \\
  & \phi_k(\vo_t) = \bigl[\psi_k(\vo_t),\, \vq_t\bigr], \nonumber \\
  \text{\pidm Inverse dynamics model:}\quad & \hat\mA^{\mathrm{idm}}_k = g\bigl(\vo_t,\, \imag\bigr), \label{eq:route_pix}
\end{align}
where $\psi_k(\vo_t) = \mathrm{pool}(\zfut)$ is the pooled future latent.
The native action (\pact) is the deployed policy and directly measures access.
The latent probe is a small per-task MLP $r$ on $\phi_k(\vo_t)$ in two variants: the \emph{frozen probe} $r_0$ (\plat) is fitted once on the base model and held fixed, conflating information loss with coordinate drift, whereas the \emph{refitted probe} $r_k$ (\platr) is refitted at each stage on past-task demonstrations.
Because fitting $r_k$ requires historical data, it serves strictly as an analytical instrument: if both $r_0$ and $r_k$ degrade, decodable task knowledge is erased; if $r_k$ holds while $r_0$ fails, knowledge survives under shifted coordinates.
The IDM (\pidm) is a network $g$ trained solely on real transitions and then frozen.
It infers actions from $\vo_t$ to $\imag$, testing whether the imagined video stays executable by a fixed reader.

We score each readout $\mathrm{R} \in \{\mathrm{act},\, \mathrm{lat},\, \mathrm{idm}\}$ by its squared error on held-out demonstrations of the base tasks:
\begin{equation}
  \err{R}_k = \E_{j \in \Tbase}\, \E_{\heldout{j}} \tfrac{1}{7H} \bigl\lVert n(\hat\mA^{\mathrm{R}}_k) - n(\chunk) \bigr\rVert^2,
  \label{eq:route_err}
\end{equation}
where $\heldout{j}$ holds validation pairs $(\vo_t, \chunk)$ of task $j$, $n(\cdot)$ normalises each action dimension to $[-1, 1]$ with statistics fixed across stages, and $7H$ is the action dimensionality.
We track relative degradation $\Delta^{\mathrm{R}}_k = \err{R}_k / \err{R}_0$ (writing $\Delta^{r_0}_k$ and $\Delta^{r_k}_k$ for the probes, while \pact and \pidm in \cref{fig:diag}a use the six raw arm dimensions over identical queries) and latent drift:
\begin{equation}
  \delta_k = \E_{j \in \Tbase} \frac{\E_{\vo \sim \data{0}^{j}} \bigl\lVert \psi_k(\vo) - \psi_0(\vo) \bigr\rVert}{\E_{\vo, \vo' \sim \data{0}^{j},\, \vo \neq \vo'} \bigl\lVert \psi_0(\vo) - \psi_0(\vo') \bigr\rVert},
  \label{eq:drift}
\end{equation}
where $\data{0}^{j}$ holds the demonstrations of task $j$ and $\delta_k = 1$ indicates that the latent has shifted by the expected base-model distance between two distinct observations of the same task.
In closed-loop evaluation, the IDM acts as the execution policy, translating each $H$-step imagined future of the WAM into motor commands.

\subsection{Access Fails Before Knowledge Is Erased}
\label{sec:forget}

Across the three LIBERO suites~\citep{liu2023libero}, Goal, Object and Spatial, our readouts of the ReGen checkpoints listed in \cref{tab:main} show that native access fails long before knowledge (\cref{tab:chain}); our reproduction, ReGen$^\ddagger$, shows the same gap (Tab.~\tabRepro, \suppl).
This early failure has three sources: latent drift against fixed readers, a native action that barely reads the imagined future, and action supervision on drifting replay frames.
Knowledge itself decays only later, leaving a window for recovery.
Per-suite errors, probe results and frame-replacement controls are given in \suppl (\secDiag).
%
%
\begin{table}[!t]
  \centering\footnotesize
  \setlength{\tabcolsep}{2.5pt}
  \caption{\textbf{Closed-loop readouts per stage.}
  Closed-loop success (\%) under ReGen-style replay (the ReGen checkpoints of \cref{tab:main}) over all tasks seen by each stage; \pact is the native action, \pidm a frozen IDM trained on clean frames reading the imagined future, and \pidm{}+J the same IDM trained with future-frame jitter (\cref{sec:sparkd}).}\vspace{-3mm}
  \begin{tabular*}{\columnwidth}{@{\extracolsep{\fill}}l cc cc cc ccc@{}}
  \toprule
  & \multicolumn{2}{c}{Stage 1} & \multicolumn{2}{c}{Stage 2} & \multicolumn{2}{c}{Stage 3} & \multicolumn{3}{c}{Stage 4} \\
  \cmidrule(lr){2-3}
  \cmidrule(lr){4-5}
  \cmidrule(lr){6-7}
  \cmidrule(lr){8-10}
  Suite & \pact & \pidm & \pact & \pidm & \pact & \pidm & \pact & \pidm & \pidm{}+J \\
  \midrule
  Goal & 70.9 & 85.4 & 35.0 & 73.5 & 20.9 & 59.8 & 30.2 & 58.0 & 76.4 \\
  Object & 69.1 & 79.1 & 61.2 & 68.0 & 71.6 & 53.1 & 61.4 & 45.2 & 97.4 \\
  Spatial & 85.1 & 92.0 & 80.0 & 85.5 & 71.6 & 78.9 & 72.8 & 75.6 & 96.0 \\
  \bottomrule
  \end{tabular*}\vspace{-5mm}
  \label{tab:chain}
\end{table}

\paragraph{Action Fails Before Imagination}
The native action (\pact) loses past tasks long before the imagined future does.
In open loop, its error on past tasks rises up to 35-fold on average over the three suites, whereas an IDM (\pidm) reading the imagined frames degrades by 2.1-fold on average (\cref{fig:diag}a).
The same holds in closed loop: even a plain IDM trained on clean frames outperforms the native action where access has collapsed, as on Goal (58.0\,\% vs.\ 30.2\,\%), and trails only where the native action still holds, as on Object (\cref{tab:chain}).

\paragraph{Latents Drift but Stay Readable}
Early latent failure is a coordinate shift relative to a static reader rather than erasure.
As representation drift $\delta_k$ grows across stages (\cref{eq:drift}), the frozen probe \plat degrades up to tenfold by stage~4 ($\Delta^{r_0}_4 \approx 10$ on Goal and 4.8-fold on Object; \cref{fig:diag}a), whereas the refitted probe \platr tracks past actions with minimal loss ($\Delta^{r_k}_k \le 1.3$).
The refitted probe alone cannot show that this information lies in the imagined future, since a probe on the unchanged current-frame latents does about as well (1.2 to 1.3).
Unlike \platr, which must be refitted to follow shifting latent coordinates, the frozen IDM \pidm stays within $\Delta^{\mathrm{idm}}_k \le 2.6$ on every suite (2.1 on average) without adaptation, likely because the frozen tokeniser decoder $\tokdec$ projects drifting latents back into a stable pixel space.

\paragraph{Action Barely Reads the Imagined Future}
Bidirectional perturbations reveal that the native action is only weakly coupled to the imagined frame (\cref{fig:diag}b).
Conditioning the imagined frame on a different action chunk shifts it by 2.9 grey levels in the base model (above the 1.2 noise floor) but by only 0.8 at stage~4 (below the 1.1 floor), while its response to the instruction grows, indicating that visual predictions follow language rather than the action.
Conversely, even in the base model, replacing the imagined future during denoising with the ground-truth future or another task's frame alters predicted actions by only 0.15 to 0.65 times the change from a new noise seed, leaving visual knowledge unable to stabilise native control.
The imagined future is still usable by a separate reader: at stage~4 of our averaged chain, a plain IDM reaches 87.0, 86.4 and 88.6\,\% on Goal, Object and Spatial from imagined frames but only 28.6, 3.4 and 6.4\,\% from the current frame (Tab.~\tabControls, \suppl).

\paragraph{Replay Observations Drift}
Because the native action scarcely reads the imagined future, its retention depends on replay supervision.
While video prediction synthesises self-consistent dynamics, the action is trained on the model's own predictions over drifting synthetic observations.
A single-stage ablation on Goal shows that rehearsing real demonstrations preserves 88.8\,\% native success, against 32.2\,\% under imagined rollouts and 12.5\,\% with no rehearsal (Tab.~\tabForget, \suppl).
Separating label from observation quality (\cref{fig:diag}c) confirms the primary failure mode: relabelling imagined rollouts with IDM actions lowers success from 32.2 to 24.5\,\%, whereas seeding each old task's rollouts from its real first frame, not a new-task scene, raises it to 52.5\,\%.
Drifting replay observations, not wrong action targets, are thus the main factor among those we tested.

\paragraph{Knowledge Decays More Slowly}
Removing replay separates the timescales of access failure and knowledge decay.
Without replay on Goal, the native action already fails every past task after 250 of the 2000 iterations of stage~2, whereas the plain IDM still succeeds on 76.0\,\% of past-task trials and falls to 1.4\,\% only at the end (Tab.~\tabNoreplay, \suppl).
Continual WAMs thus undergo progressive knowledge decay, but access fails much earlier, leaving a window for recovery.

\subsection{Stability vs. Imagination}
\label{sec:matters}
%

\begin{table}[!tb]
  \centering\footnotesize
  \setlength{\tabcolsep}{3pt}
  \caption{\textbf{Trunk stability vs.\ imagination.}
  Stage-2 success (\%) under ReGen-style replay on base (0 to 5), new (6, 7) and all tasks; BC reads the current frame, the plain IDM also the imagined one.}
  \vspace{-3mm}
  \begin{tabular*}{\columnwidth}{@{\extracolsep{\fill}}ll ccc ccc@{}}
  \toprule
  & & \multicolumn{3}{c}{LIBERO-Goal} & \multicolumn{3}{c}{LIBERO-Object} \\
  \cmidrule(lr){3-5}
  \cmidrule(l){6-8}
  Trunk & Policy & Base & New & All & Base & New & All \\
  \midrule
  \multirow{2}{*}{Per task} & BC & 93.3 & 96.0 & 94.0 & 96.3 & 99.0 & 97.0 \\
  & IDM & 68.3 & 89.0 & 73.5 & 60.3 & 91.0 & 68.0 \\
  \midrule
  \multirow{2}{*}{Shared} & BC & 19.0 & 89.0 & 36.5 & 98.0 & 98.0 & 98.0 \\
  & IDM & 73.0 & 62.0 & 70.2 & 59.3 & 62.0 & 60.0 \\
  \midrule
  \multirow{2}{*}{Frozen ImageNet} & BC & 80.0 & 92.0 & 83.0 & 79.7 & 85.0 & 81.0 \\
  & IDM & 37.7 & 60.0 & 43.2 & 4.3 & 19.0 & 8.0 \\
  \bottomrule
  \end{tabular*}\vspace{-5mm}
  \label{tab:matters}
\end{table}

To test whether imagination protects skills or only provides a stable pixel interface, we compare the plain IDM against capacity-matched behaviour cloning (BC) policies reading only the current frame (\cref{tab:matters}) at stage~2 of ReGen-style replay, where imagined futures still retain most past tasks; Spatial and further controls are reported in \suppl (\secTrunk).

\paragraph{Per-Task Policies Need No Imagination}
When each task has its own network, tasks cannot interfere, isolating what imagination adds on its own.
Here, future frames offer no advantage: single-frame BC outperforms the plain IDM on every suite, reaching 94.0\,\% versus 73.5\,\% on Goal, 97.0\,\% versus 68.0\,\% on Object and 99.2\,\% versus 85.5\,\% on Spatial.
The current frame likely suffices for one task, whereas generated futures introduce synthesis artefacts, so without shared parameters imagination does not protect skills.

\paragraph{On a Shared Trunk, the Representation Decides}
Once tasks share a vision trunk, retention depends on whether that trunk offers a stable, general representation, not on whether the reader sees the future.
On Goal, BC on a frozen trunk trained on the base tasks collapses to 19.0\,\% on those tasks while still solving the new ones (89.0\,\%), whereas an IDM on such a trunk keeps 73.0\,\%, likely because inferring actions from frame transitions favours inter-frame dynamics over memorised trajectories.
A frozen ImageNet trunk restores BC to 80.0\,\%, and neither task identity nor larger heads prevent the collapse, so it comes from the representation of the shared trunk rather than missing imagination.
On Object and Spatial, shared BC does not collapse (98.0 and 95.8\,\%), and task diversity does not explain the difference.

\paragraph{A Stable Reader Must Also Fit Its Input}
A stable reader helps only if it is also calibrated to imagined frames.
At stage~2, the frozen ImageNet trunk that rescues BC reaches only 8.0\,\% to 43.2\,\% on imagined frames, below an IDM trunk trained on demonstrations (60.0\,\% to 74.2\,\%), likely because generic features do not tolerate generative blur and artefacts.
Training the IDM with future-frame jitter adds this tolerance: at stage~2 it raises the per-task IDM from 73.5, 68.0 and 85.5\,\% to 89.8, 98.8 and 97.2\,\% on Goal, Object and Spatial, and the IDM on the shared trunk from 70.2, 60.0 and 74.2\,\% to 89.2, 95.0 and 92.8\,\% (Tab.~\tabMattersFull, \suppl), and it still reaches 76.4\,\% to 97.4\,\% at stage~4 (\cref{tab:chain}).
Because jitter also lets the IDM lean on the current frame, \cref{sec:forget} measures knowledge with the plain IDM only.
A reader for imagined frames must therefore be frozen and robust to synthesis artefacts, which is how \ourdecoder is built.

Overall, imagined futures matter in continual WAMs not because control requires predictive simulation, but because pixels offer a stable medium for reading surviving task knowledge after native access fails.
\ourmethod (\cref{sec:address}) restores access from either side of the representation-readout interface: by reading the surviving imagined future with a fixed reader robust to its artefacts, or by freezing the representation so the native action stays aligned.

\section{\ourmethod: Stabilising Access}
\label{sec:address}

\begin{figure*}[!t]
  \centering
  \includegraphics[width=\textwidth]{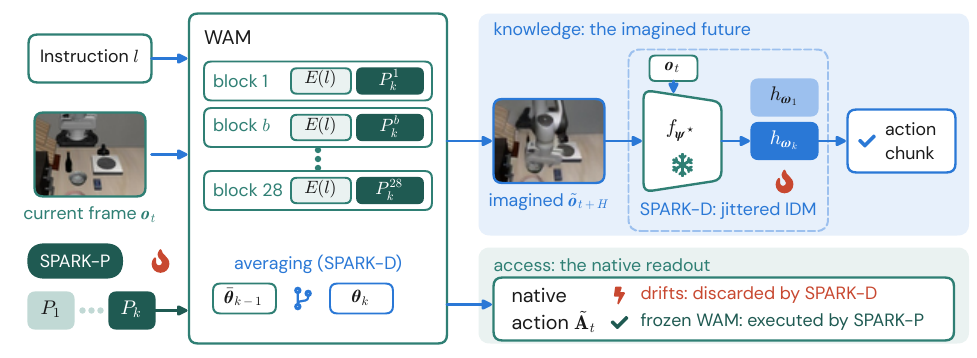}\vspace{-5mm}
  \caption{\textbf{Overview of \ourmethod.}
  From the current frame $\vo_t$ and instruction $l$, the WAM generates an imagined frame $\imag$ and a native action $\pchunk$.
  \ourdecoder (blue) keeps fine-tuning the WAM with generative replay and weight averaging, but discards the drifting native action and executes the chunk decoded from $\vo_t$ and $\imag$ by a frozen, jitter-trained IDM trunk $\trunkstar$ and a per-task head $\head{k}$.
  \ourprefix (green) freezes the WAM and learns one prefix $\mP_k$ per new task, appended to the instruction embedding $\mE(l)$ in every block, so its native action can be executed directly.
  Flames mark trained and snowflakes frozen parameters.}\vspace{-5mm}
  \label{fig:readout}
\end{figure*}

Continual WAMs lose access long before task knowledge decays (\cref{sec:forget}), because representation drift and ungrounded replay misalign the native action with the internal states that still retain the task.
\ourmethod restores this alignment without storing past demonstrations (\cref{fig:readout}), offering one route for each side of the representation-readout interface: \ourdecoder (\cref{sec:sparkd}) stabilises the readout, decoding actions from the imagined future of a WAM that keeps fine-tuning, whereas \ourprefix (\cref{sec:prefix}) stabilises the representation, freezing the WAM to avoid interference altogether.

\subsection{Decoding Actions from the Imagined Future}
\label{sec:sparkd}

The imagined future stays readable long after the native action fails: while the latents drift, a frozen IDM reading it degrades by at most 2.6-fold (\cref{sec:forget}), consistent with the frozen tokeniser decoder $\tokdec$ mapping drifting latents back into a fixed pixel space.
\ourdecoder exploits this by separating visual adaptation in the WAM from motor readout in an external inverse dynamics model, composed of a shared visual trunk $\trunkstar$ and lightweight per-task action heads $\{\head{j}\}$.

\paragraph{Task Readouts}
We jointly train the trunk $\trunk$ and the base-task heads on real base demonstrations, freeze the trunk as $\trunkstar$, and then fit only a dedicated head $\head{k}$ on $\data{k}$ when each new task $k$ arrives.
Every readout parameter is frozen once trained, preventing new tasks from overwriting past motor mappings and ensuring that continual drift can reach execution only through the imagined future $\imag$.

\paragraph{Future-Frame Jitter}
A readout trained only on real frames degrades on generated futures, which carry blur and synthesis artefacts (\cref{sec:matters}).
We therefore train $\trunkstar$ and each head with asymmetric corruption: the current observation $\vo_t$ stays clean, like the camera frame received at deployment, whereas the real future frame is always perturbed with photometric changes, Gaussian noise and small spatial shifts, and usually blurred.
Without fine appearance cues, the trunk learns coarse inter-frame motion robust to artefacts, but it also learns to rely partly on $\vo_t$, as shown by the frame-replacement controls in \suppl (\secControls).

\paragraph{Weight Averaging}
The WAM itself keeps fine-tuning on $\data{k} \cup \replay$ under its standard objective, which still lets the imagined dynamics drift slowly over a long sequence (\cref{sec:forget}).
We therefore keep an anchored running average of the WAM weights~\citep{kozal2024clewi,yadav2026retain}: from $\avg{1} = \vtheta_1$, each later stage $k$ fine-tunes $\avg{k-1}$ to obtain $\vtheta_k$ and sets
\begin{equation}
  \avg{k} = \alpha\,\vtheta_k + (1-\alpha)\,\avg{k-1}, \qquad \alpha \in (0, 1],
  \label{eq:averaging}
\end{equation}
where $\alpha$ balances stability against adaptation, and $\avg{k}$ serves both as the deployed generator and as the replay synthesiser for stage $k+1$.
Averaging usually limits plasticity, but here new motor skills are learnt by the heads, so $\avg{k}$ only needs to preserve the visual dynamics they read.

\paragraph{Deployment}
Given $(\vo_t, l)$, the averaged WAM $\avg{k}$ samples $\imag$, and its native chunk $\pchunk$ is discarded.
The instruction selects head $j$ by matching, just as continual imitation learning activates the adapter of the task at hand~\citep{liu2024tail}, and the executed chunk is
\begin{equation}
  \hchunk = \head{j}\Bigl(\trunkstar\bigl(\vo_t,\, \imag\bigr)\Bigr).
  \label{eq:sparkd_act}
\end{equation}

\subsection{Avoiding Interference with a Frozen WAM}
\label{sec:prefix}

\ourdecoder restores access after drift has occurred, but still fine-tunes the full WAM and synthesises replay at every stage.
\ourprefix, the representation side of \ourmethod, removes drift at its source: the backbone $\vtheta_0$ is never fine-tuned, so earlier tasks keep their native behaviour by construction and need no replay, while each new skill is learnt through a few task-specific parameters.

\paragraph{Task Prefixes}
In each of the $B$ transformer blocks, visual and action latents $\mZ$ attend to the instruction embeddings $\mE(l)$ through cross-attention $\mathrm{CA}_b$.
Following prefix tuning~\citep{li2021prefix,wang2022dualprompt}, \ourprefix assigns each new task $k$ a prefix $\mP_k = \{\mP_k^b\}_{b=1}^{B}$ of $L$ learnable tokens, appended to the instruction in every block:
\begin{equation}
  \mZ \leftarrow \mZ + \mathrm{CA}_b\bigl(\mZ,\, [\,\mE(l);\, \mP_k^b\,]\bigr), \qquad b = 1, \dots, B.
  \label{eq:prefix}
\end{equation}
Because cross-attention conditions visual and action latents alike, one prefix steers the imagined future, the native action and the value estimate together, so a new task can run on its native action without an external reader.

\paragraph{Prefix Training}
Each prefix is initialised from the instruction embedding of its task and trained under the joint WAM objective on that task's demonstrations alone, with $\vtheta_0$ fixed:
\begin{equation}
  \mP_k^\star = \arg\min_{\mP}\, \E_{\vx \sim \data{k}} \bigl[ \Ls(\vtheta_0, \mP;\, \vx) \bigr].
  \label{eq:prefix_obj}
\end{equation}
A prefix is needed in every block, since learnt input tokens alone steer the frozen backbone far less effectively, as shown by the design ablation in \suppl (\secPrefix).

%

\begin{table*}[!t]
  \centering\footnotesize
  \caption{\textbf{Continual learning on three LIBERO suites.}
  ER, RAR and Seq.\ FT rows are from \citet{govind2026regen} (n/r: not reported); ReGen: checkpoints of \citet{govind2026regen} evaluated with our pipeline; ReGen$^\ddagger$: our reproduction; Task ID: per-task parameters selected by instruction.
  \emph{Final}: success over all ten tasks after stage~4; shaded: \ourmethod; $^\dagger$: full decoder per task; \ourboth$^\dagger$ runs \ourprefix through the decoders of \ourdecoder$^\dagger$; bold and underline mark the best and second-best results among data-free methods.}
  \vspace{-3mm}
  \resizebox{\textwidth}{!}{%
  \setlength{\tabcolsep}{4.5pt}
  \begin{tabular}{@{}l c c cccc c cccc c cccc@{}}
  \toprule
  & & & \multicolumn{4}{c}{LIBERO-Goal} & & \multicolumn{4}{c}{LIBERO-Object} & & \multicolumn{4}{c}{LIBERO-Spatial} \\
  \cmidrule(lr){4-7}
  \cmidrule(lr){9-12}
  \cmidrule(lr){14-17}
  Method & Replay & Task ID & FWT $\uparrow$ & NBT $\downarrow$ & AUC $\uparrow$ & Final $\uparrow$ &  & FWT $\uparrow$ & NBT $\downarrow$ & AUC $\uparrow$ & Final $\uparrow$ &  & FWT $\uparrow$ & NBT $\downarrow$ & AUC $\uparrow$ & Final $\uparrow$  \\
  \midrule
  \multicolumn{17}{l}{\emph{Uses old-task data or simulator access}} \\
  ER~\citep{govind2026regen} & real & -- & 94.0 & 7.2 & 92.4 & n/r &  & 95.7 & 4.8 & 93.4 & n/r &  & 86.4 & $-$0.3 & 87.8 & n/r  \\
  RAR~\citep{govind2026regen} & sim. & -- & 92.8 & 15.4 & 82.6 & n/r &  & 96.9 & 3.0 & 95.2 & n/r &  & 87.0 & 0.0 & 85.8 & n/r  \\
  \midrule
  \multicolumn{17}{l}{\emph{Data-free}} \\
  Seq.\ FT~\citep{govind2026regen} & -- & -- & 90.6 & 100.0 & 10.3 & n/r &  & 92.7 & 82.6 & 24.9 & n/r &  & 87.4 & 99.8 & 10.8 & n/r \\
  ReGen~\citep{govind2026regen} & gen. & -- & 88.4 & 61.9 & 39.2 & 30.2 &  & 95.6 & 33.3 & 65.8 & 61.4 &  & 86.0 & 13.7 & 77.4 & 72.8 \\
  ReGen$^\ddagger$ & gen. & -- & 87.8 & 72.4 & 37.3 & 11.8 &  & 94.4 & 55.3 & 44.2 & 37.0 &  & 82.0 & 76.7 & 31.2 & 9.6 \\
  Average~\citep{kozal2024clewi} & gen. & -- & 78.6 & 58.9 & 45.2 & 20.0 &  & 85.8 & 33.2 & 62.3 & 57.8 &  & 63.6 & 69.9 & 34.5 & 2.0 \\
  LoRA~\citep{hu2022lora} & -- & \checkmark & \underline{91.2} & 17.4 & 75.0 & 77.8 &  & 95.4 & 21.7 & 73.4 & 77.0 &  & 85.6 & 3.1 & 84.2 & 83.2 \\
  \midrule
  \rowcolor{oursbg}\ourdecoder$^\dagger$ & gen. & \checkmark & 90.8 & \underline{1.0} & \underline{89.5} & 89.8 &  & 95.8 & \textbf{$-$2.6} & \textbf{98.2} & \underline{97.4} &  & \underline{92.0} & \underline{$-$4.8} & \textbf{96.2} & \underline{94.8} \\
  \rowcolor{oursbg}\ourdecoder & gen. & \checkmark & 86.6 & 1.9 & 86.7 & 84.6 &  & \underline{96.6} & 0.3 & 96.3 & \underline{97.4} &  & 85.8 & \textbf{$-$6.4} & 92.4 & 89.2 \\
  \midrule
  \multicolumn{17}{l}{\emph{Frozen WAM, never updated}} \\
  \rowcolor{oursbg}\ourprefix & -- & \checkmark & 90.0 & \textbf{0.0} & 89.3 & \underline{90.0} &  & 95.4 & \underline{0.0} & 95.0 & 95.4 &  & 85.2 & 0.0 & 87.0 & 85.2 \\
  \rowcolor{oursbg}\ourboth$^\dagger$ & -- & \checkmark & \textbf{95.0} & \textbf{0.0} & \textbf{94.8} & \textbf{95.0} &  & \textbf{97.6} & \underline{0.0} & \underline{97.1} & \textbf{97.6} &  & \textbf{95.0} & 0.0 & \underline{96.0} & \textbf{95.0} \\
  \bottomrule
  \end{tabular}}\vspace{-5mm}
  \label{tab:main}
\end{table*}

\paragraph{Deployment}
At test time, the instruction selects the prefix of its task by exact matching, as in \ourdecoder; matching to the nearest stored instruction embedding also routes all eight paraphrases we tested to their tasks.
Each prefix is active only for its task, so adding a skill never changes earlier skills, and prefixes can be trained in parallel.


\section{Experiments}
\label{sec:exp}


\noindent\textbf{Datasets.}
Following \citet{govind2026regen}, we evaluate on three LIBERO suites~\citep{liu2023libero}: LIBERO-Goal, LIBERO-Object, and LIBERO-Spatial (Goal, Object, and Spatial).
Goal requires diverse motions in one kitchen, Object involves similar pick-and-place motions across ten objects, and Spatial repeats one skill across ten bowl layouts.
Each sequence starts with six base tasks (0--5; 50 demonstrations each), followed by four sequential tasks (6--9), evaluating all seen tasks after each stage.

\noindent\textbf{Implementation.}
We use Cosmos-Policy~\citep{kim2026cosmospolicy}, a video diffusion transformer.
Continual training follows ReGen~\citep{govind2026regen}, with 2000 iterations per stage.
\ourdecoder averages WAM weights ($\alpha=0.5$) and uses a frozen ResNet-18~\citep{he2016resnet} trunk, trained on base tasks with future-frame jitter, to encode current and imagined frames from both cameras with proprioception for per-task heads.
\ourdecoder$^\dagger$ instead trains a full jittered decoder per task.
\ourprefix freezes the base WAM and learns a 32-token prefix in all 28 cross-attention blocks per new task.
Decoders and prefixes use only task demonstrations (\suppl \secImpl).

\noindent\textbf{Metrics.}
Following ReGen~\citep{govind2026regen}, we evaluate closed-loop success over 50 trials per task with one evaluation seed.
We report final success after stage 4, forward transfer (FWT), negative backward transfer (NBT), and area under the success curve (AUC)~\citep{liu2023libero}.

\noindent\textbf{Competitors.}
We compare against experience replay (ER) and Rollouts-as-Replay (RAR), which require stored demonstrations or simulator access, and data-free baselines including sequential fine-tuning, ReGen, weight averaging~\citep{kozal2024clewi}, and per-task LoRA~\citep{hu2022lora}.
Each rank-16 LoRA adapter is trained on its task on the frozen stage-1 WAM without replay and selected by instruction.
ER, RAR, and sequential fine-tuning results are from ReGen~\citep{govind2026regen}.
ReGen denotes the authors' checkpoints evaluated with our pipeline, while ReGen$^\ddagger$ is our reproduction using their public code and our training budget.
Although ReGen$^\ddagger$ exhibits greater forgetting, both show the action-imagination gap.

\subsection{Access Under Continual and Frozen Training}
\label{sec:exp_sparkd}

\noindent\textbf{Recovering Access with \ourdecoder.}
Under continual fine-tuning, \ourdecoder recovers access across all three suites, reaching 84.6, 97.4 and 89.2\,\% final success on Goal, Object and Spatial, gains of \gain{72.8}, \gain{60.4} and \gain{79.6} points over ReGen$^\ddagger$ (\cref{tab:main}).
On Goal, it reduces negative backward transfer from 72.4\,\% to 1.9\,\%, whereas the native action of the same averaged WAM reaches only 20.0\,\% (\gain{64.6} points for \ourdecoder).
Using a separate decoder per task (\mbox{\ourdecoder$^\dagger$}) further raises final success to 89.8\,\% on Goal and 94.8\,\% on Spatial, outperforming per-task LoRA adapters (77.8, 77.0 and 83.2\,\%) across all three suites at lower storage (\suppl \secSparkD).
Although per-task behaviour cloning succeeds without a world model (\cref{sec:matters}), these results show that imagined futures recover control when native actions fail, providing \gain{26} to \gain{32} points over current-frame-only decoding on Object and Spatial under ReGen-style replay (\suppl \secControls).

\noindent\textbf{Preserving Access with \ourprefix.}
On a frozen backbone, \ourprefix keeps the native readout calibrated while task-specific prefixes supply the new skills (\cref{tab:prefix}).
Without a prefix and without replay, the frozen base model fails on every new Goal task with its native action (0.0\,\%), yet per-task decoders reading its imagined futures already reach 69.5\,\%: prompted with an unseen instruction in a familiar scene, the model still imagines much of the right motion, whereas its native action never learnt these tasks.
The decoders fail where this imagination fails, on tasks 6 and 9 (52\,\% and 30\,\%), and prefixes that correct the imagined future raise decoded success on those tasks to 96\,\% and 94\,\% (\gain{44} and \gain{64} points), so the bottleneck is the task dynamics in the imagined future rather than the decoder.
Executed natively, \ourprefix lifts new-task success on Goal from 0.0\,\% to 84.5\,\% and reaches 90.0\,\% across all ten tasks (\cref{tab:main}), with the six base tasks held at 93.7\,\% by construction.
On Object, where tasks differ mainly in the named object, the decoders already reach 98.5\,\% on the unadapted model while its native action reaches only 8.5\,\%, so the prefixes mainly unlock native execution (\gain{87.0} points, to 95.5\,\%).

%

\begin{table}[!t]
  \centering\footnotesize
  \setlength{\tabcolsep}{2pt}
  \caption{\textbf{Frozen-WAM prefixes.}
  Success (\%) without replay; base tasks 0 to 5 run the unchanged base WAM, and new tasks 6 to 9 optionally add a prefix.
  Rows marked \pact use the native action and \pidm the full decoders of \mbox{\ourdecoder$^\dagger$}; \emph{Stores} counts added parameters per task, and the last row is \ourboth$^\dagger$ (\cref{tab:main}).}
  \vspace{-3mm}
  \begin{tabular*}{\columnwidth}{@{\extracolsep{\fill}}lc ccc ccc@{}}
  \toprule
  & & \multicolumn{3}{c}{Goal} & \multicolumn{3}{c}{Object} \\
  \cmidrule(lr){3-5}
  \cmidrule(l){6-8}
  Prefix, readout & Stores & Base & New & All & Base & New & All \\
  \midrule
  None, \pact & 0 & 93.7 & 0.0 & 56.2 & 95.3 & 8.5 & 60.6 \\
  None, \pidm & 11.5M & 94.0 & 69.5 & 84.2 & 96.3 & 98.5 & 97.2 \\
  \ourprefix, \pact & 0.92M & 93.7 & 84.5 & 90.0 & 95.3 & 95.5 & 95.4 \\
  \rowcolor{oursbg}\ourprefix, \pidm & 12.4M & 94.0 & \textbf{96.5} & \textbf{95.0} & 96.3 & \textbf{99.5} & \textbf{97.6} \\
  \bottomrule
  \end{tabular*}\vspace{-3mm}
  \label{tab:prefix}
\end{table}

\noindent\textbf{Why an Access Gap Persists Without Drift.}
Even with frozen weights, native actions fail to fully exploit imagination.
Decoders trained without prefix-generated rollouts improve \ourprefix's new-task success on Goal from 84.5\,\% to 96.5\,\% (\gain{12.0} points), including task 6 (52\,\% to 96\,\%; \cref{tab:prefix}).
Across all tasks, decoded execution raises success from 90.0 to 95.0\,\% on Goal, 95.4 to 97.6\,\% on Object, and 85.2 to 95.0\,\% on Spatial (\ourboth$^\dagger$ in \cref{tab:main}), serving as a readout analysis rather than a third intervention.
This reflects weak action-imagination coupling (\cref{sec:forget}): replacing the imagined frame changes native actions by only 0.08 to 0.32 times the noise-seed variation, and conditioning actions on the frame does not resolve the gap (\suppl \secPrefix).
Thus, access fails through both drift and unreliable replay supervision during continual updates, and weak action-imagination coupling even with frozen weights.
Training-time consistency improves stage-2 success from 23.9 to 33.4\,\%, but native-action success still falls to 12.8\,\% by stage 4 (\suppl \secCons).

\subsection{Ablation Study}
\label{sec:exp_ablation}

To verify which components drive the access recovery in \cref{tab:main} and test our diagnosis that readout stability is critical, we next isolate each element of \ourdecoder and examine the effect of continually updating the decoder (\cref{tab:ablation}).

\noindent\textbf{Components of \ourdecoder.}
\Cref{tab:ablation} adds the components of \ourdecoder$^\dagger$ one at a time to our ReGen reproduction at stage~4.
On Goal, weight averaging alone leaves native execution at 20.0\,\% against 11.8\,\% for ReGen$^\ddagger$, because the action remains only weakly coupled to the imagined future (\cref{sec:forget}).
In contrast, reading the imagined future of the same ReGen$^\ddagger$ checkpoint through a plain frozen IDM already raises success to 59.4\,\% (\gain{47.6} points).
Either addition then closes most of the remaining gap: future-frame jitter lets the reader tolerate synthesis artefacts (\cref{sec:matters}) and reaches 87.8\,\%, averaging without jitter slows the decay of the imagined future and reaches 87.0\,\%, and both together yield 89.8\,\%.
On Object and Spatial, jitter raises the plain IDM from 55.2 and 58.6\,\% to 99.0 and 93.6\,\% (\gain{43.8} and \gain{35.0} points), ahead of averaging without jitter (86.4 and 88.6\,\%), while adding averaging to jitter changes little (97.4 and 94.8\,\%).
Reading the imagined future through a frozen IDM is thus the main ingredient of \ourdecoder; jitter is the more consistent way to make this reader robust, and averaging adds most on Goal (\gain{2.0} points over jitter alone).

%

\begin{table}[!t]
  \centering\footnotesize
  \setlength{\tabcolsep}{2pt}
  \caption{\textbf{Ablation of \ourdecoder.}
  Stage-4 success (\%) on Goal, Object and Spatial, adding components to our reproduction of ReGen (ReGen$^\ddagger$, \cref{tab:main}); \ourdecoder$^\dagger$ uses a full decoder per task.}
  \vspace{-3mm}
  \begin{tabular*}{\columnwidth}{@{\extracolsep{\fill}}l ccc ccc@{}}
  \toprule
  & IDM & Jit. & Avg. & Goal & Object & Spatial \\
  \midrule
  ReGen$^\ddagger$ & -- & -- & -- & 11.8 & 37.0 & 9.6 \\
  \quad + Averaging only & -- & -- & \checkmark & 20.0 & 57.8 & 2.0 \\
  \quad + IDM & \checkmark & -- & -- & 59.4 & 55.2 & 58.6 \\
  \quad + Jitter & \checkmark & \checkmark & -- & 87.8 & \textbf{99.0} & 93.6 \\
  \rowcolor{oursbg}\quad + Avg. (\ourdecoder$^\dagger$) & \checkmark & \checkmark & \checkmark & \textbf{89.8} & 97.4 & \textbf{94.8} \\
  \midrule
  IDM + Avg., no Jitter & \checkmark & -- & \checkmark & 87.0 & 86.4 & 88.6 \\
  \rowcolor{oursbg}\ourdecoder (shared trunk) & \checkmark & \checkmark & \checkmark & 84.6 & 97.4 & 89.2 \\
  \bottomrule
  \end{tabular*}\vspace{-5mm}
  \label{tab:ablation}
\end{table}

\noindent\textbf{Trunk Sharing and Readout Stability.}
Replacing unconstrained per-task decoders with the single frozen visual trunk of \ourdecoder incurs a modest 5.2-point trade-off on Goal (84.6\,\% versus 89.8\,\%) while reducing per-task decoder storage about 36-fold.
Each new skill trains only a 0.32M-parameter head, and deployment adds one ResNet-18 pass per action chunk, negligible next to iterative diffusion denoising.
In contrast, continually updating the readout reintroduces catastrophic forgetting: on Goal at stage~4, fine-tuning a shared head across sequential tasks collapses success to 7.0\,\%, a head trained jointly on all ten tasks reaches only 52.2\,\%, and fine-tuning the shared trunk yields 13.0\,\% (\suppl \secSparkD).
Recovering access therefore requires a stable interface on both sides: task knowledge must persist in the imagined future, and the readout must remain fixed.
\section{Conclusion}
\label{sec:conclusion}

We show that catastrophic forgetting in continual World Action Models largely reflects impaired access to retained knowledge rather than its erasure, although that knowledge also decays, more slowly, without replay.
Latent drift, drifting replay supervision and weak action-imagination coupling drive this failure, and retention depends on a stable representation-readout interface rather than on imagination itself.
Accordingly, \ourmethod preserves skills without stored demonstrations: \ourdecoder recovers actions from surviving imagination, while \ourprefix learns new skills with a frozen backbone.
Continual robot policies should therefore be evaluated through both retained knowledge and deployable access, since imagined futures may remain actionable after the model's own action fails.


{
    \small
    \bibliographystyle{ieeenat_fullname}
    \bibliography{main}
}

\maketitlesupplementary
\appendix
\compactfloats
\setcounter{table}{0}\renewcommand{\thetable}{S\arabic{table}}\renewcommand{\theHtable}{S\arabic{table}}
\setcounter{figure}{0}\renewcommand{\thefigure}{S\arabic{figure}}\renewcommand{\theHfigure}{S\arabic{figure}}
\setcounter{equation}{0}\renewcommand{\theequation}{S\arabic{equation}}\renewcommand{\theHequation}{S\arabic{equation}}
\setcounter{algorithm}{0}\renewcommand{\thealgorithm}{S\arabic{algorithm}}\renewcommand{\theHalgorithm}{S\arabic{algorithm}}

\noindent
This supplement extends the main paper's finding that early forgetting in continual world action models is primarily lost \emph{access} to retained knowledge, not erasure of the skill itself.
\Cref{sec:setup_supp} expands the protocol of Secs.~3.1 and~5 with implementation details and a controlled comparison of ReGen\footnote{\url{https://huggingface.co/mgovind7/REGEN}} (published weights, our evaluation) against our matched-budget reproduction ReGen$^\ddagger$.
\Cref{sec:more_diag} deepens the Sec.~3 diagnosis with per-suite knowledge-versus-access readouts, grounded-replay ablations, and stability-versus-imagination controls.
\Cref{sec:sparkd_supp,sec:prefix_supp} detail the two access-restoring interfaces of Sec.~4, \ourdecoder and \ourprefix.
\Cref{sec:cons} formulates the consistency regulariser behind the negative result of Sec.~5.1, showing that training-time latent alignment does not restore durable native access.
\Cref{sec:real_supp} then tests the same protocol on a real Franka FR3 arm with three tasks learnt in sequence, comparing the native action of ReGen$^\ddagger$ with \ourdecoder$^\dagger$ and \ourprefix (\cref{tab:real}); videos of every method and task appear in the supplementary archive.
\Cref{sec:limitations} closes with limitations.

\paragraph{Setting and Notation}
Following Sec.~3.1, a WAM first learns base tasks 0 to 5 and then one new task per stage (tasks 6 to 9) without storing earlier demonstrations, rehearsing prior tasks via ReGen-style imagined episodes.
Goal, Object and Spatial denote the three LIBERO suites.
We query each model through three interfaces: its native action \pact; latent probes on imagined-future features, either frozen at the base stage \plat or refitted at each stage \platr; and an inverse dynamics model (IDM) \pidm that infers actions from the current frame and the imagined future frame.
\emph{Knowledge} is task information that remains decodable from the model's representations; \emph{access} is its deployable expression through the native action.
\ourdecoder recovers access by reading actions from the imagined future of a weight-averaged WAM with a frozen shared trunk and a lightweight per-task head; \ourprefix freezes the WAM, inserts a learnt prefix per new task into every block, and retains the native action.
\ourdecoder$^\dagger$ denotes the variant with a full decoder per task.

\section{Experimental Setup}
\label{sec:setup_supp}

\subsection{Implementation Details}
\label{sec:impl_supp}

\paragraph{World Action Models}
We use Cosmos-Policy~\citep{kim2026cosmospolicy}, a 2B-parameter WAM built on Cosmos-Predict2~\citep{nvidia2025cosmospredict2}.
Each action chunk holds $H=16$ steps of 7 action dimensions in simulation and 8 on the real robot, and inference uses five denoising steps with $\sigma_{\max}=80$ and $\sigma_{\min}=4$.

\paragraph{Continual Training}
The base stage follows the training pipeline of \citet{govind2026regen}, with the video tokeniser decoder frozen.
Each subsequent stage trains for 2000 iterations with a batch of 16 per GPU on four A100 (64\,GB) GPUs, and weight averaging, used by \ourdecoder and the Average baseline, sets $\alpha=0.5$.

\paragraph{Decoders}
The IDM $g$ behind the \pidm readout and the full per-task decoders of \ourdecoder$^\dagger$ share the same architecture: a ResNet-18 backbone~\citep{he2016resnet} operating on concatenated current and future frames from both cameras (12 channels at $128 \times 128$ resolution).
Concatenating these visual features with the 9-dimensional proprioceptive state and passing the result through two linear layers predicts the full $16 \times 7$ action chunk, totalling 11.5M parameters.
These decoders train only on the recorded demonstrations of each LIBERO task, for 6000 steps with batch size 256 and AdamW (learning rate $3 \cdot 10^{-4}$ with cosine decay).
By contrast, the decoder of \ourdecoder reuses the same 11.2M-parameter trunk trained on tasks 0 to 5 and frozen thereafter, paired with a task-specific two-layer MLP head over pooled features (0.32M parameters).
During training with future-frame jitter, we apply a random gain in $[0.75, 1.25]$, an intensity offset of up to 25 grey levels, Gaussian noise with $\sigma=6$ grey levels, spatial shifts of up to 6 pixels, and Gaussian blur with probability $0.9$.
The diagnostic IDMs of Sec.~3 are trained on clean future frames without jitter and read the ReGen models without weight averaging, whereas the frame controls of \cref{tab:controls} read our weight-averaged chain.

\paragraph{Prefixes}
Each prefix holds $L=32$ tokens of width 1024 across each of the 28 cross-attention blocks of the diffusion transformer.
The tokens are initialised from the instruction's T5 embeddings~\citep{raffel2020t5} and appended to each block's context via a forward hook.
Each prefix trains for 2000 iterations using AdamW with learning rate $10^{-2}$ and no weight decay, a batch size of 16 per GPU across four GPUs, and stage~1 action normalisation statistics.
%
%
\begin{algorithm}[t]
  \caption{Latent probes and drift on a continual chain}
  \label{alg:probe}
  \begin{algorithmic}[1]
    \Require Checkpoints $\vtheta_0,\dots,\vtheta_K$; 16 train and 8 held-out demos $(\vo, \va)$ per base task
    \For{$k=0,\dots,K$}
      \State $\psi_k(\vo) \gets \mathrm{pool}\bigl(\zfut(\vtheta_k,\vo)\bigr)$
      \Statex\hspace*{2.5em}\textcolor{gray}{$\triangleright$~$4\times4$ pooled future latent}
      \State $\phi_k(\vo) \gets [\psi_k(\vo),\,\vq(\vo)]$
      \Statex\hspace*{2.5em}\textcolor{gray}{$\triangleright$~concatenate proprioception}
      \State fit probe $r_k$ on $\{\phi_k(\vo)\}$ from the 16 train demos
      \Statex\hspace*{2.5em}\textcolor{gray}{$\triangleright$~freeze $r_0$ after $k=0$}
      \State $e^{r_k}_k \gets \mathrm{err}(r_k\circ\phi_k)$, \quad $e^{r_0}_k \gets \mathrm{err}(r_0\circ\phi_k)$
      \Statex\hspace*{2.5em}\textcolor{gray}{$\triangleright$~refitted vs.\ frozen readout on 8 held-out demos}
      \State compute $\delta_k$ from $\psi_k$ and $\psi_0$
      \Statex\hspace*{2.5em}\textcolor{gray}{$\triangleright$~normalised drift, Eq.~(6)}
    \EndFor
    \State \Return $\{e^{r_k}_k,\, e^{r_0}_k,\, \delta_k\}_{k=0}^K$
  \end{algorithmic}
\end{algorithm}

\paragraph{Probes and Action Error}
Actions are normalised with the statistics of stage~1, because ReGen recomputes them at every stage and comparisons across checkpoints require a common scale.
The normalised error $\err{R}$ of Sec.~3.2 is the squared error averaged over the $7H=112$ entries of a chunk and over observations sampled every 8 frames from 8 held-out demonstrations per task.
Demonstrations 8 to 23 of each task fit the probes and demonstrations 8 to 49 train the IDM, so neither sees the held-out ones.
\Cref{alg:probe} summarises how the refitted and frozen probes separate still-decodable action information from a readout that remains usable.

\subsection{Reproducing ReGen}
\label{sec:repro_supp}

A fair diagnosis requires separating the ReGen recipe from the forgetting phenomenon itself.
We therefore compare ReGen~\citep{govind2026regen} (published weights, our evaluation) with our reproduction ReGen$^\ddagger$ under a shared evaluation pipeline (\cref{tab:repro}).

%
%
\begin{table*}[t]
  \centering\small
  \caption{\textbf{ReGen comparisons.}
  The access gap appears under both the published ReGen weights of \citet{govind2026regen} (our evaluation) and our matched-budget reproduction ReGen$^\ddagger$.
  FWT, NBT and AUC after stage~4 as in Tab.~3; \emph{Final}: success over all ten tasks with the native action \pact or a jitter-trained IDM \pidm{}+J (shaded).}
  \setlength{\tabcolsep}{5pt}
  \begin{tabular}{@{}l rrrrr c rrrrr c rrrrr@{}}
  \toprule
  & \multicolumn{5}{c}{LIBERO-Goal} & & \multicolumn{5}{c}{LIBERO-Object} & & \multicolumn{5}{c}{LIBERO-Spatial} \\
  \cmidrule(lr){2-6}
  \cmidrule(lr){8-12}
  \cmidrule(lr){14-18}
  Method & FWT & NBT & AUC & \pact Final & \cellcolor{oursbg}\pidm{}+J & & FWT & NBT & AUC & \pact Final & \cellcolor{oursbg}\pidm{}+J & & FWT & NBT & AUC & \pact Final & \cellcolor{oursbg}\pidm{}+J \\
  \midrule
  ReGen & 88.4 & 61.9 & 39.2 & 30.2 & \cellcolor{oursbg}76.4 & & 95.6 & 33.3 & 65.8 & 61.4 & \cellcolor{oursbg}97.4 & & 86.0 & 13.7 & 77.4 & 72.8 & \cellcolor{oursbg}96.0 \\
  ReGen$^\ddagger$ & 87.8 & 72.4 & 37.3 & 11.8 & \cellcolor{oursbg}87.8 & & 94.4 & 55.3 & 44.2 & 37.0 & \cellcolor{oursbg}99.0 & & 82.0 & 76.7 & 31.2 & 9.6 & \cellcolor{oursbg}93.6 \\
  \bottomrule
  \end{tabular}
  \label{tab:repro}
\end{table*}

\paragraph{Evaluation Pipeline}
ReGen denotes the published weights of \citet{govind2026regen}, evaluated with our pipeline.
ReGen$^\ddagger$ is obtained by retraining from the same stage-1 weights with their public code, task order, 2000 iterations per stage and 10 imagined episodes per old task.
The two therefore share stage~1 and diverge only in the later stages (\cref{tab:repro}).

\paragraph{Recipe Differences}
Both runs match closely after stage~2 on Goal old-task retention (22.6\,\% vs.\ 25.7\,\%) before diverging later through three recipe changes.
First, the effective batch is 64 instead of 1920 (40 per GPU across four GPUs with 12 gradient-accumulation steps), so each stage sees about $30\times$ fewer samples and the replay-to-new-task mix varies more between updates.
Second, action normalisation statistics stay fixed at stage~1 rather than being recomputed each stage.
Third, Spatial replay is seeded from new-task observations rather than old-task layouts as in \citet{govind2026regen}; because Spatial varies layout across tasks, rehearsing old instructions in new layouts explains the steeper forgetting there.
For a fair comparison among the methods we train, every continually fine-tuned row of Tab.~3, including weight averaging and \ourdecoder, uses this same smaller budget rather than ReGen's original one.

\paragraph{Effect on Conclusions}
The recipe gap changes how badly the native action forgets, but not the diagnosis of Sec.~3.3: early forgetting is lost access to retained knowledge, not erasure of the skill in the imagined future.
A separate jitter-trained IDM reading that future recovers 76.4\,\% / 97.4\,\% / 96.0\,\% final success on ReGen (Goal / Object / Spatial) and 87.8\,\% / 99.0\,\% / 93.6\,\% on ReGen$^\ddagger$, up from native-action rates of 30.2\,\% / 61.4\,\% / 72.8\,\% and 11.8\,\% / 37.0\,\% / 9.6\,\%, respectively (\cref{tab:repro}).
Despite about $30\times$ fewer samples per stage, an IDM reading ReGen$^\ddagger$ still exceeds the native action of ReGen on every suite and matches or exceeds the IDM readout of ReGen on Goal and Object, so a usable imagined future does not require ReGen's original continual budget.
The access gap therefore appears in both runs, so it is not an artefact of our recipe.
Sec.~3.3 uses ReGen for the diagnosis; Sec.~5 uses ReGen$^\ddagger$ as the matched-budget baseline when comparing methods.

\section{Forgetting in Continual WAMs}
\label{sec:more_diag}

To rule out alternative explanations for the Sec.~3 diagnosis and isolate what continual updates actually change inside a WAM, we provide three sets of supporting experiments.
\Cref{sec:probes_supp} tests whether forgetting erases latent action information or merely shifts coordinates across suites (Sec.~3.2).
\Cref{sec:replay_supp} isolates what generative replay preserves and why native execution degrades (Sec.~3.3).
\Cref{sec:trunk_supp} tests whether retention needs the WAM's imagined future rather than just a frozen per-task readout (Sec.~3.4), while the frame-replacement controls verifying that the decoder reads imagined futures appear in \cref{sec:controls_supp}.

\subsection{Knowledge vs.\ Access Readouts}
\label{sec:probes_supp}

%
%
\begin{table}[t]
  \centering\small
  \setlength{\tabcolsep}{3.5pt}
  \caption{\textbf{Open-loop error.}
  Old-task arm-action error (tasks 0 to 5) under ReGen-style replay, relative to the base model: the native action \pact degrades by more than an order of magnitude while a frozen IDM \pidm reading the imagined future stays near the base scale.}
  \begin{tabular*}{\columnwidth}{@{\extracolsep{\fill}}l rrrr c rrrr@{}}
  \toprule
  & \multicolumn{4}{c}{\pact native action} & & \multicolumn{4}{c}{\pidm IDM} \\
  \cmidrule(lr){2-5}
  \cmidrule(lr){7-10}
  Suite & S1 & S2 & S3 & S4 & & S1 & S2 & S3 & S4 \\
  \midrule
  Goal & 28.3 & 48.2 & 42.8 & 44.6 & & 1.39 & 1.91 & 2.40 & 2.59 \\
  Object & 45.8 & 44.7 & 44.7 & 43.6 & & 1.55 & 1.78 & 1.94 & 2.23 \\
  Spatial & 9.8 & 12.3 & 17.6 & 17.6 & & 1.09 & 1.21 & 1.38 & 1.58 \\
  \midrule
  Mean & 27.9 & 35.1 & 35.0 & 35.3 & & 1.34 & 1.63 & 1.91 & 2.13 \\
  \bottomrule
  \end{tabular*}
  \label{tab:openloop}
\end{table}

\paragraph{Action vs.\ Imagination}
If early forgetting were erasure of skill, both the native action and an IDM reading the imagined future would degrade together.
\Cref{tab:openloop} reports the per-suite stage values behind the native-action and IDM curves of Fig.~2a; the figure summarises them by mean and range.
Both readers answer identical queries from 8 held-out demonstrations per task; the IDM is trained on clean frames, and the error is the mean squared error of the six arm dimensions in raw action units, normalised by the base-model error.
By stage~4 the mean native ratio reaches 35.3, against 2.13 for the IDM.
Per suite, the native ratios are 44.6, 43.6 and 17.6 on Goal, Object and Spatial, while the IDM reaches 2.59, 2.23 and 1.58.
The imagined future therefore continues to carry actionable dynamics long after native control collapses.

%
%
\begin{table}[t]
  \centering\small
  \setlength{\tabcolsep}{4pt}
  \caption{\textbf{Latent drift.}
  Drift and cosine similarity of the imagined-future latent, with old-task action error (tasks 0 to 5) of the native action \pact, a probe refitted at each stage and the frozen base-stage probe: features relocate under high cosine similarity, so a fixed reader fails while a refitted probe does not.}
  \begin{tabular}{@{}lrr c rrr@{}}
  \toprule
  & \multicolumn{2}{c}{Imagined-future latent} & & \multicolumn{3}{c}{Old-task action error} \\
  \cmidrule(lr){2-3}
  \cmidrule(lr){5-7}
  Stage & drift & cosine & & \pact native & \platr refitted & \plat frozen \\
  \midrule
  \multicolumn{7}{@{}l}{\emph{LIBERO-Goal, ReGen-style replay}} \\
  base & 0 & 1.00 & & 0.003 & 0.050 & 0.050 \\
  1 & 0.36 & 0.983 & & 0.078 & 0.056 & 0.102 \\
  2 & 0.55 & 0.963 & & 0.101 & 0.061 & 0.204 \\
  3 & 0.66 & 0.948 & & 0.090 & 0.065 & 0.385 \\
  4 & 0.72 & 0.939 & & 0.096 & 0.061 & \textbf{0.515} \\
  \midrule
  \multicolumn{7}{@{}l}{\emph{LIBERO-Object, ReGen-style replay}} \\
  base & 0 & 1.00 & & 0.003 & 0.051 & 0.051 \\
  1 & 0.38 & 0.989 & & 0.071 & 0.066 & 0.077 \\
  2 & 0.55 & 0.980 & & 0.077 & 0.066 & 0.118 \\
  3 & 0.68 & 0.970 & & 0.079 & 0.065 & 0.169 \\
  4 & 0.83 & 0.955 & & 0.078 & 0.066 & \textbf{0.244} \\
  \midrule
  \multicolumn{7}{@{}l}{\emph{LIBERO-Goal, our weight-averaged chain}} \\
  3 & 0.33 & 0.988 & & 0.080 & 0.059 & 0.121 \\
  4 & 0.39 & 0.983 & & 0.085 & 0.061 & \textbf{0.193} \\
  \bottomrule
  \end{tabular}
  \label{tab:drift}
\end{table}

\paragraph{Latent Drift}
We next ask whether sequential training erases action information in the latent or merely shifts the coordinates a fixed reader relies on (Sec.~3.2).
\Cref{tab:drift} reports the probe values behind Fig.~2a for Goal and Object, together with the drift and cosine similarity between stage-$k$ and base features.
Drift is the normalised distance of Eq.~(6): the distance between a task's stage-$k$ and base features divided by the typical distance between distinct inputs of that task, with probes reading real observations from 8 held-out demonstrations per task and action units fixed at stage~1.
For the weight-averaged chain we report stages~3 and~4 only, with drift, cosine and the frozen probe measured relative to stage~1 (shared with the ReGen-style block).
As drift grows to 0.72 on Goal and 0.83 on Object, cosine stays high (0.939 and 0.955), so the features relocate relative to the base map without rotating into a different geometry.
The frozen probe rises from 0.050 to 0.515 on Goal ($\Delta^{r_0}_4 \approx 10$) and from 0.051 to 0.244 on Object (4.8-fold), against a refitted probe that remains between 0.056 and 0.066 ($\Delta^{r_k}_k \le 1.3$).
On the weight-averaged chain, Goal drift relative to stage~1 reaches 0.33 and 0.39 at stages~3 and~4, and the frozen stage-1 probe 0.121 and 0.193, while the refitted probe stays at 0.059 to 0.061.
Although a refitted probe on current-frame latents performs similarly (1.2 to 1.3; Sec.~3.2) and closed-loop imagined-frame readouts (Tab.~1) establish that the skill itself survives, these probes confirm that sequential updates shift latent coordinates relative to a fixed readout rather than erasing decodable structure.

\subsection{Role of Replay}
\label{sec:replay_supp}
%
%
\begin{table}[!t]
  \centering\small
  \setlength{\tabcolsep}{6pt}
  \caption{\textbf{Grounded supervision.}
  Closed-loop success (\%) on Goal tasks 0 to 7 after one continual stage from the same checkpoint: imagined replay preserves IDM-readable visual dynamics far better than native control, and that survival requires video supervision during rehearsal.
  Rows using real replay serve as oracle upper bounds outside the data-free setting.}
  \begin{tabular*}{\columnwidth}{@{\extracolsep{\fill}}ll rr@{}}
  \toprule
  Rehearsal source & Denoising objective & \pact Native & \pidm IDM \\
  \midrule
  None & Action only & 12.5 & 12.2 \\
  None & Video + action & 12.5 & 13.8 \\
  \rowcolor{oursbg}Imagined (ReGen) & Video + action & 32.2 & 76.8 \\
  \midrule
  Real (control) & Action only & 81.0 & 12.5 \\
  Real (control) & Video + action & 88.8 & 86.8 \\
  \bottomrule
  \end{tabular*}
  \label{tab:forget}
\end{table}

\paragraph{Grounded Supervision}
Generative replay could in principle preserve either native control, visual dynamics, or both.
\Cref{tab:forget} isolates the effects of rehearsal source and training objective after one continual stage on Goal (Sec.~3.3).
Rehearsing imagined rollouts raises native-action success only modestly, from 12.5\,\% without replay to 32.2\,\%, whereas a plain frozen IDM reading the trained model's imagined futures recovers 76.8\,\%.
By comparison, rehearsing real demonstrations under the joint video-and-action objective yields 88.8\,\% native success and 86.8\,\% IDM success, showing that synthetic replay preserves most of the decodable visual dynamics despite failing to sustain native control.
Crucially, this surviving visual knowledge depends on explicit video supervision during rehearsal: training on real demonstrations with an action-only loss preserves native execution (81.0\,\%) but collapses IDM readout success to 12.5\,\%, near the no-replay baselines (12.2 to 13.8\,\%).

%
%
\begin{table}[!t]
  \centering\small
  \setlength{\tabcolsep}{3.5pt}
  \caption{\textbf{Replay labels vs.\ observations.}
  Old-task native-action (\pact) error and closed-loop success (\%) on Goal after stage~2 across replay variants, extending Fig.~2c: correcting action labels does not help, whereas seeding from old-task start frames does.
  Real replay serves as an oracle reference outside the data-free setting.}
  \begin{tabular*}{\columnwidth}{@{\extracolsep{\fill}}ll rr@{}}
  \toprule
  Old-task replay & Extra storage & \pact Error $\downarrow$ & \pact Success $\uparrow$ \\
  \midrule
  No replay & none & 0.135 & 12.5 \\
  ReGen replay & none & 0.044 & 32.2 \\
  \quad + IDM action labels & per-task IDM & 0.045 & 24.5 \\
  \rowcolor{oursbg}\quad + old-task start frames & 1 frame / task & 0.029 & 52.5 \\
  \midrule
  Real replay (reference) & real demos & 0.005 & 88.8 \\
  \bottomrule
  \end{tabular*}
  \label{tab:align}
\end{table}

\paragraph{Replay Observations}
Native-action degradation during rehearsal could stem from noisy action targets, drifting visual states, or both.
\Cref{tab:align} pairs the closed-loop success rates of Fig.~2c with open-loop old-task action errors on Goal after stage~2.
Relabelling ReGen's synthetic rollouts with actions inferred by per-task IDMs neither reduces open-loop error (0.044 to 0.045) nor recovers closed-loop success (32.2\,\% to 24.5\,\%).
By contrast, seeding each replayed rollout from a stored real initial frame of the corresponding old task, rather than from a new-task observation, reduces open-loop action error from 0.044 to 0.029 and raises closed-loop success to 52.5\,\%.
Native-action forgetting during generative replay is therefore driven primarily by covariate shift in the synthetic replay observations rather than inaccurate action supervision.

%
%
\begin{table}[!t]
  \centering\small
  \setlength{\tabcolsep}{6pt}
  \caption{\textbf{Training without replay.}
  Closed-loop success (\%) on Goal after stage~2 without replay across training budgets: native access collapses within 250 iterations, while a plain frozen IDM (\pidm) reading imagined frames retains prior-task knowledge (0 to 6) far longer before gradual erasure (all seen: 0 to 7).}
  \begin{tabular*}{\columnwidth}{@{\extracolsep{\fill}}ll rrrr@{}}
  \toprule
  & & \multicolumn{4}{c}{Iterations} \\
  \cmidrule(l){3-6}
  Reader & Tasks & 250 & 500 & 1000 & 2000 \\
  \midrule
  \multirow{2}{*}{\pact Native} & old 0 to 6 & 0.0 & 0.0 & 0.0 & 0.0 \\
  & all 0 to 7 & 12.5 & 12.5 & 12.5 & 12.5 \\
  \midrule
  \multirow{2}{*}{\pidm Plain IDM} & old 0 to 6 & 76.0 & 68.6 & 17.4 & 1.4 \\
  & all 0 to 7 & 79.0 & 72.5 & 27.8 & 13.8 \\
  \bottomrule
  \end{tabular*}
  \label{tab:noreplay}
\end{table}

\paragraph{Knowledge Decay}
Without replay, access and knowledge need not collapse on the same timescale.
\Cref{tab:noreplay} tracks stage-2 training on Goal without replay across increasing iteration budgets, where each budget is an independent run initialised from the same stage-1 checkpoint (evaluated over 25 trials per task below 2000 iterations).
Within just 250 iterations, the native action (\pact) drops to 0.0\,\% across all seven prior tasks (0 to 6), leaving overall success (0 to 7) pinned at 12.5\,\% solely from solving the single new stage-2 task.
Over the same horizon, a plain frozen IDM (\pidm) reading imagined frames retains 76.0\,\% success on prior tasks at 250 iterations and 68.6\,\% at 500 iterations, before gradually eroding to 17.4\,\% at 1000 iterations and 1.4\,\% at the full 2000-iteration budget.
Native execution therefore collapses almost immediately under distribution shift, whereas the underlying generative dynamics erode only gradually.

\subsection{Stability vs.\ Imagination}
\label{sec:trunk_supp}
%
%
\begin{table*}[!t]
  \centering\small
  \setlength{\tabcolsep}{3pt}
  \caption{\textbf{Full trunk controls.}
  Stage-2 ReGen success (\%) on base (0 to 5), new (6 and 7) and all tasks across all three suites, extending Tab.~2: a frozen shared trunk collapses for current-frame BC on Goal yet recovers under an IDM that reads the imagined future with jitter.
  BC reads only the current frame, whereas IDM also reads the imagined future frame; ID supplies task identity to the trunk, and double dashes mark omitted controls.}
  \setlength{\tabcolsep}{6pt}
  \begin{tabular*}{\textwidth}{@{\extracolsep{\fill}}ll rrr rrr rrr@{}}
  \toprule
  & & \multicolumn{3}{c}{Goal} & \multicolumn{3}{c}{Object} & \multicolumn{3}{c}{Spatial} \\
  \cmidrule(lr){3-5}
  \cmidrule(lr){6-8}
  \cmidrule(l){9-11}
  Trunk & Policy & Base & New & All & Base & New & All & Base & New & All \\
  \midrule
  \multirow{3}{*}{Per task} & BC & 93.3 & 96.0 & 94.0 & 96.3 & 99.0 & 97.0 & 99.3 & 99.0 & 99.2 \\
  & IDM & 68.3 & 89.0 & 73.5 & 60.3 & 91.0 & 68.0 & 84.0 & 90.0 & 85.5 \\
  & IDM + jitter & 87.0 & 98.0 & 89.8 & 98.3 & 100.0 & 98.8 & 97.0 & 98.0 & 97.2 \\
  \midrule
  \multirow{4}{*}{Trained on 0--5} & BC & 19.0 & 89.0 & 36.5 & 98.0 & 98.0 & 98.0 & 95.7 & 96.0 & 95.8 \\
  & BC + ID & 22.0 & 85.0 & 37.8 & -- & -- & -- & -- & -- & -- \\
  & IDM & 73.0 & 62.0 & 70.2 & 59.3 & 62.0 & 60.0 & 78.0 & 63.0 & 74.2 \\
  \rowcolor{oursbg}& IDM + jitter & 89.0 & 90.0 & 89.2 & 94.0 & 98.0 & 95.0 & 93.0 & 92.0 & 92.8 \\
  \midrule
  Trained on 6--9 & BC & 79.0 & 34.0 & 67.8 & -- & -- & -- & -- & -- & -- \\
  \midrule
  \multirow{2}{*}{Frozen ImageNet} & BC & 80.0 & 92.0 & 83.0 & 79.7 & 85.0 & 81.0 & 95.0 & 86.0 & 92.8 \\
  & IDM & 37.7 & 60.0 & 43.2 & 4.3 & 19.0 & 8.0 & 22.3 & 67.0 & 33.5 \\
  \bottomrule
  \end{tabular*}
  \label{tab:matters_full}
\end{table*}

\paragraph{Shared Trunk}
If retention required only a stable readout, a frozen trunk that never reads the WAM's imagined future should support old-task control once paired with per-task heads.
\Cref{tab:matters_full} extends Tab.~2 with Spatial, a reverse trunk trained on tasks 6 to 9, and future-frame jitter as in \ourdecoder.
Shared trunks are frozen after pretraining on tasks 0 to 5, 6 to 9, or ImageNet, then paired with per-task heads; current-frame BC never reads the WAM.
On Goal, BC fails on the tasks the trunk saw and generalises to the rest: training on 0 to 5 yields 19.0\,\% on base versus 89.0\,\% on new tasks, while training on 6 to 9 inverts this to 79.0\,\% versus 34.0\,\%.
Task identity leaves base BC at 22.0\,\%, and heads from 0.02M to 1.7M parameters stay within 17 to 24\,\%, so the collapse is in the trunk features rather than task ambiguity or head capacity.
By contrast, a jitter-trained IDM on the same frozen 0 to 5 trunk reads inter-frame transitions from the imagined future and reaches 89.2\,\%, 95.0\,\% and 92.8\,\% overall on Goal, Object and Spatial, showing that stable per-task heads succeed only when grounded in the WAM's imagined transitions.

%
%
\begin{table}[!t]
  \centering\small
  \setlength{\tabcolsep}{4pt}
  \caption{\textbf{Task diversity.}
  Stage-4 success (\%) on our weight-averaged chain, averaged over three four-task sets per diversity level (own shared trunk each): the IDM-BC gap barely moves with action-trajectory diversity, so kinematic heterogeneity does not explain the Goal collapse.
  Gap: IDM (\ourdecoder) minus current-frame BC, in percentage points.}
  \begin{tabularx}{\columnwidth}{X rr c rr}
  \toprule
  & \multicolumn{2}{c}{Goal} & & \multicolumn{2}{c}{Object} \\
  \cmidrule(lr){2-3}
  \cmidrule(lr){5-6}
  Policy & Low & High & & Low & High \\
  \midrule
  BC & 31.0 & 27.8 & & 97.8 & 97.2 \\
  BC + task id & 37.7 & 31.2 & & 98.7 & 97.2 \\
  \rowcolor{oursbg}\pidm IDM (\ourdecoder) & 94.3 & 87.0 & & 98.5 & 96.7 \\
  \midrule
  Gap (IDM $-$ BC) & 63.3 & 59.2 & & 0.7 & $-$0.5 \\
  \bottomrule
  \end{tabularx}
  \label{tab:diversity}
\end{table}

\paragraph{Task Diversity}
An alternative explanation is that Goal's action trajectories are simply more heterogeneous than Object's, so a shared trunk collapses for kinematic rather than representational reasons.
\Cref{tab:diversity} tests this by measuring action-trajectory diversity as the pairwise distance between mean cumulative action trajectories, normalised by within-task spread.
For each suite we train a shared trunk on three low- and three high-diversity four-task subsets (diversity 1.75 to 2.71 vs.\ 5.28 to 6.05 on Goal; 0.51 to 0.92 vs.\ 1.71 to 1.80 on Object).
Because all four evaluated tasks jointly supervise the trunk in both regimes, the $\mathrm{IDM}-\mathrm{BC}$ gap barely moves with diversity (63.3 vs.\ 59.2 points on Goal; 0.7 vs.\ $-$0.5 on Object), ruling out kinematic heterogeneity as the cause of the Goal collapse.

\section{\ourdecoder}
\label{sec:sparkd_supp}

Following Sec.~4.1, we provide additional training details, computational overhead, and input-attribution controls for \ourdecoder.

\subsection{Training and Overhead}
\label{sec:sparkd_train_supp}

\paragraph{Training}
The IDM of \ourdecoder is trained on real demonstrations, where $\ell_j(\vpsi, \vomega)$ denotes the squared error between predicted and demonstrated action chunks on task $j$.
We first jointly optimise the visual trunk and base-task heads on $\Tbase$ for 6000 steps, after which the trunk parameters are frozen:
\begin{equation}
  \bigl(\vpsi^\star, \{\vomega_j^\star\}_{j\in\Tbase}\bigr) = \arg\min_{\vpsi,\, \{\vomega_j\}} \sum_{j\in\Tbase} \ell_j(\vpsi, \vomega_j).
  \label{eq:trunk}
\end{equation}
When each subsequent task $k \notin \Tbase$ arrives, only its dedicated head is trained for 3000 steps:
\begin{equation}
  \vomega_k^\star = \arg\min_{\vomega}\, \ell_k(\vpsi^\star, \vomega).
  \label{eq:sparkd}
\end{equation}
\Cref{alg:sparkd} summarises the complete continual loop with the weight averaging of Eq.~(7), and Tab.~5 isolates the contribution of each component.

\paragraph{Overhead}
Adding a new skill requires training only a 0.32M-parameter head while the 11.2M-parameter trunk remains frozen.
At deployment, the IDM adds a single ResNet-18 forward pass per action chunk, which is negligible compared with iterative diffusion denoising.
Per task, \ourdecoder stores 0.32M parameters, \ourdecoder$^\dagger$ stores 11.5M, and a \ourprefix prefix stores 0.92M.

\paragraph{Readout Stability}
Keeping the readout plastic reintroduces catastrophic forgetting: on Goal at stage~4 of our weight-averaged chain, sequentially fine-tuning a single shared head on the frozen trunk without instruction routing collapses success to 7.0\,\%, succeeding only on the final task (70\,\%) and failing on all earlier ones.
Training that single shared head jointly across all ten tasks reaches only 52.2\,\%, confirming that one head also lacks the capacity to represent every skill.
Fine-tuning the shared trunk alongside each new head without distillation yields 13.0\,\%, erasing every base task to 0.0\,\% while reaching 0\,\%, 32\,\%, 34\,\% and 64\,\% on tasks 6 to 9.
By contrast, pairing the frozen trunk with dedicated per-task heads preserves 84.6\,\% success on the exact same chain.
%
%
\begin{algorithm}[!t]
  \caption{\ourdecoder: frozen jitter-trained trunk, per-task heads and weight-averaged generative replay}
  \label{alg:sparkd}
  \begin{algorithmic}[1]
    \Require Base demonstrations $\data{0}$; sequential task demonstrations $\data{1},\dots,\data{K}$; stage-1 WAM $\vtheta_1$; averaging weight $\alpha \in (0, 1]$
    \State Fit $(\vpsi^\star,\{\vomega_j^\star\}_{j\in\Tbase})$ on $\data{0}$ with jittered futures, then freeze $\vpsi^\star$ \Comment{\cref{eq:trunk}}
    \State $\avg{1}\gets\vtheta_1$ \Comment{seed averaged chain from stage-1 WAM}
    \State Fit $\vomega_1^\star$ on $\data{1}$ with jittered futures and frozen $\vpsi^\star$ \Comment{\cref{eq:sparkd}}
    \For{$k=2,\dots,K$}
      \State $\replay\gets$ episodes imagined by $\avg{k-1}$ for every $l\in\Told$, seeded from initial frames of $\data{k}$ \Comment{generative replay}
      \State $\vtheta_k\gets$ fine-tune $\avg{k-1}$ on $\data{k}\cup\replay$ \Comment{unchanged WAM objective}
      \State $\avg{k}\gets\alpha\,\vtheta_k+(1-\alpha)\,\avg{k-1}$ \Comment{Eq.~(7)}
      \State Fit $\vomega_k^\star$ on $\data{k}$ with jittered futures and frozen $\vpsi^\star$ \Comment{\cref{eq:sparkd}}
    \EndFor
    \State \textbf{Inference:} given $(\vo_t, l)$, match $l$ to task index $j$ and sample $\imag$ from $\avg{K}$
    \State Execute $\hchunk = \head{j}\bigl(\trunkstar(\vo_t,\imag)\bigr)$ \Comment{Eq.~(8)}
  \end{algorithmic}
\end{algorithm}

\subsection{What the Decoder Reads}
\label{sec:controls_supp}
%
%
\begin{table}[!htb]
  \centering\small
  \setlength{\tabcolsep}{5pt}
  \caption{\textbf{Imagined-frame controls (no jitter).}
  Stage-4 success (\%) of our weight-averaged chain when altering the frame read by a full decoder trained without jitter.
  Success collapses without the imagined future, so this unjittered readout is a knowledge probe rather than a current-frame shortcut.}
  \begin{tabular*}{\columnwidth}{@{\extracolsep{\fill}}l rrr@{}}
  \toprule
  Frame given to the decoder & Goal & Object & Spatial \\
  \midrule
  Imagined, patches shuffled & 7.4 & 0.0 & 0.0 \\
  Black frame & 10.0 & 0.0 & 0.0 \\
  Current frame & 28.6 & 3.4 & 6.4 \\
  Imagined, wrong instruction & 49.4 & 84.2 & 74.2 \\
  Imagined, blurred & 68.2 & 76.6 & 86.0 \\
  Imagined frame & \textbf{87.0} & \textbf{86.4} & \textbf{88.6} \\
  \bottomrule
  \end{tabular*}
  \label{tab:controls}
\end{table}

\paragraph{Without Jitter}
A decoder supports the knowledge claim only if it depends on the imagined future rather than current-frame shortcuts.
\Cref{tab:controls} perturbs the future frame supplied to a full unjittered decoder at stage~4 of our weight-averaged chain.
Replacing the imagined frame with the current observation drops success from 87.0\,\%, 86.4\,\% and 88.6\,\% to 28.6\,\%, 3.4\,\% and 6.4\,\% on Goal, Object and Spatial, while a black frame or shuffled patches yield at most 10.0\,\%.
Milder appearance corruption is far less disruptive: blurring the imagined frame preserves coarse layout while stripping fine detail, retaining 68.2\,\%, 76.6\,\% and 86.0\,\% success.
Conditioning the WAM on a mismatched instruction lowers success to 49.4\,\% on Goal and 74.2\,\% on Spatial, whereas Object remains high (84.2\,\%) because scene geometry largely determines the imagined object interaction.
An unjittered decoder thus tracks the motion depicted in the imagined future rather than current-frame cues or task biases.
%
%
\begin{table}[!htb]
  \centering\small
  \setlength{\tabcolsep}{5pt}
  \caption{\textbf{Imagined-frame controls (with jitter).}
  Same frame perturbations as \cref{tab:controls}, but for jitter-trained per-task decoders on the published ReGen weights at stage~4.
  Jitter makes the decoder tolerant of current-frame and degraded futures, so we treat it as a deployable access interface rather than a pure knowledge probe.}
  \begin{tabular*}{\columnwidth}{@{\extracolsep{\fill}}l rrr@{}}
  \toprule
  Frame given to the decoder & Goal & Object & Spatial \\
  \midrule
  Imagined, patches shuffled & 50.0 & 22.8 & 29.0 \\
  Black frame & 53.0 & 55.6 & 50.0 \\
  Current frame & 71.6 & 65.8 & 69.6 \\
  Imagined, wrong instruction & 77.0 & 93.2 & 93.4 \\
  Imagined, blurred & 76.4 & 97.8 & 94.6 \\
  Imagined frame & 76.4 & 97.4 & 96.0 \\
  \bottomrule
  \end{tabular*}
  \label{tab:controls_jit}
\end{table}

\paragraph{With Jitter}
\Cref{tab:controls_jit} applies the same frame perturbations to jitter-trained per-task decoders on the published ReGen weights at stage~4, so the layout matches \cref{tab:controls} while the training recipe and checkpoint differ.
Unlike the unjittered case, these decoders tolerate blur and mismatched instructions, and still achieve 71.6\,\%, 65.8\,\% and 69.6\,\% success on Goal, Object and Spatial when given the current frame in place of the imagined future.
Future-frame jitter therefore encourages the decoder to fall back on the current observation whenever synthetic futures are degraded, blending imagined-future decoding with a current-frame policy.
Even so, the imagined frame still contributes gains of 31.6 and 26.4 percentage points over the current frame on Object and Spatial, compared with 4.8 points on Goal where ReGen's imagined future has itself deteriorated (Tab.~1).
We therefore use open-loop errors and the plain unjittered IDM (which fails without the imagined future in \cref{tab:controls}) to measure retained knowledge, and treat jitter-trained decoders as a deployable access interface.

\section{\ourprefix}
\label{sec:prefix_supp}

Following Sec.~4.2, we present additional architectural, sample-efficiency, and action-coupling ablations for \ourprefix.

\paragraph{Design Choices}
Inserting prefixes into every transformer block is essential: placing five learnt instruction tokens solely at the input reaches at most 32\,\% on task~7, compared with 100\,\% using layer-wise prefixes across all blocks.
Explicitly routing action generation through the predicted future frame is likewise counterproductive: conditioning a second action-denoising pass on the imagined frame reduces new-task success from 82.5\,\% (single-pass prefixes) to 62.0\,\%.

\paragraph{Per-Task Success}
On Goal, per-task decoders reading the unadapted base model achieve 52\,\%, 100\,\%, 96\,\% and 30\,\% on tasks 6 to 9, rising to 96\,\%, 100\,\%, 96\,\% and 94\,\% once task prefixes are added.
With native execution, \ourprefix averages 84.5\,\% across tasks 6 to 9 (Tab.~4), with task~6 remaining the main bottleneck at 52\,\% despite its imagined future supporting 96\,\% decoded success.

\paragraph{Demonstrations and Paraphrases}
Prefixes remain effective under scarce supervision: when trained on 10 demonstrations per task instead of 50, native execution still reaches 78.5\,\% on the new tasks, and even single-demonstration training achieves 33.0\,\%.
At test time, selecting the prefix via nearest-neighbour cosine similarity over stored instruction embeddings routes all eight tested paraphrases to their correct tasks, yielding 83.5\,\% new-task success against 84.5\,\% with exact instruction matching under the same evaluation seed.

\paragraph{Swap Test}
The swap test quantifies how strongly the native action depends on the imagined future during denoising.
On held-out demonstration states, we replace the noisy future-frame latents at every denoising step with those of either the ground-truth future or another task's future at the matching noise level, and normalise the resulting shift in predicted actions by the shift induced by resampling the random noise seed.
A ratio near or below 1 indicates that the native action is insensitive to the imagined future: we observe ratios of 0.15 to 0.65 on the base model (tasks 0 to 5) and 0.08 to 0.32 for \ourprefix (tasks 6 to 9).
As a positive control, explicitly training the action stream to condition on clean future frames raises this sensitivity ratio to 1.8 to 10.6, yet standard one-pass joint generation remains insensitive to its own imagined future (0.07 to 0.29).

\section{Consistency Regulariser}
\label{sec:cons}

Following the negative result of Sec.~5.1, we detail the training-time consistency regulariser and its evaluation across continual stages.

\paragraph{Formulation}
Rather than decoding actions from imagined frames at test time, one can attempt to align the native action with the imagined future during training.
A frozen latent head $D$, fitted at stage~1, predicts an action chunk from the clean-latent future estimate in the same forward pass, and the native action is pulled towards this target on replayed samples via an auxiliary loss added to the diffusion objective:
\begin{equation}
  \begin{split}
    \Ls_{\mathrm{cons}} &= \frac{\lambda}{N_{\mathrm{rep}}}\sum_{b} m_b\,\1[\sigma_b\le\sigma_{\mathrm{c}}]\,\bigl\lVert \tilde\mA_b-\hat\mA_b\bigr\rVert^2, \\
    \hat\mA_b &= \operatorname{sg}\bigl(D(\mathrm{pool}(\hat\vx_{0,b}^{\mathrm{fut}}),\,\vq_b,\,\log\sigma_b)\bigr).
  \end{split}
  \label{eq:cons}
\end{equation}
Here $\hat\vx_0$ denotes the clean-latent prediction, $\tilde\mA$ is the action chunk decoded from the action slot, $\hat\mA$ is the chunk inferred from the imagined future, $\vq$ is proprioception, $\sigma$ is the diffusion noise level, $m_b \in \{0,1\}$ masks replayed samples ($N_{\mathrm{rep}}=\sum_b m_b$), and $\operatorname{sg}$ applies a stop-gradient so that the native action tracks the imagined future rather than vice versa (\cref{alg:cons}).
Because a probe fitted on sampled latents suffers an error of 1.1 to 2.3 on noisy training-step latents, we train $D$ directly on forward-pass features conditioned on $\log\sigma$.
Even with noise conditioning, its prediction error remains 0.08 to 0.09 for $\sigma \le 4$ (roughly five times that of the model's own decoded action), so we gate the regulariser to low-noise steps with $\sigma_{\mathrm{c}}=4$.
%
%
\begin{algorithm}[!htb]
  \caption{One training step with the consistency regulariser}
  \label{alg:cons}
  \begin{algorithmic}[1]
    \Require Model $\vtheta$; frozen noise-aware head $D$; batch of new-task demonstrations and imagined replay with mask $m_b \in \{0, 1\}$ ($m_b = 1$ for replay, $N_{\mathrm{rep}} = \sum_b m_b$)
    \State Sample noise level $\sigma_b$, corrupt latents, and predict clean latents $\hat\vx_{0,b}$ \Comment{standard diffusion step}
    \State $\Ls \gets \Ls_{\mathrm{diff}}(\vtheta)$
    \State $\tilde\mA_b \gets \mathrm{decode}(\hat\vx_{0,b}^{\mathrm{act}})$ \Comment{native action chunk}
    \State $\hat\mA_b \gets \operatorname{sg}\bigl(D(\mathrm{pool}(\hat\vx_{0,b}^{\mathrm{fut}}),\,\vq_b,\,\log\sigma_b)\bigr)$ \Comment{stop-gradient future readout}
    \State $\Ls \gets \Ls + \frac{\lambda}{N_{\mathrm{rep}}}\sum_b m_b\,\1[\sigma_b\le\sigma_{\mathrm{c}}]\,\bigl\lVert\tilde\mA_b-\hat\mA_b\bigr\rVert^2$ \Comment{\cref{eq:cons}}
    \State Update $\vtheta$ using $\nabla_\vtheta\Ls$
  \end{algorithmic}
\end{algorithm}

\paragraph{Result}
On Goal at stage~2 (native action across tasks 0 to 7, averaged over three training seeds), adding $\Ls_{\mathrm{cons}}$ raises mean success from 23.9\,\% to 33.4\,\% at $\lambda=1$ (and 32.8\,\% at $\lambda=5$), though one of the three seeds yields zero gain.
When continued to stage~4 with $\lambda=1$ and weight averaging, native-action success still collapses to 12.8\,\%, whereas \ourdecoder reading the exact same checkpoint achieves 84.0\,\%.
Training-time latent alignment thus offers only a modest, seed-sensitive boost over a single stage without establishing a durable bridge to native execution, reinforcing our diagnosis and motivating test-time decoding from pixel-space futures.

\section{Real-Robot Experiment}
\label{sec:real_supp}
%
%
\begin{table*}[!t]
  \centering\small
  \setlength{\tabcolsep}{4pt}
  \caption{\textbf{Real-robot continual learning.}
  Sub-stage success (\%) on a Franka FR3 arm after sequential training on T1 $\to$ T2 $\to$ T3 (10 scored trials per task): ReGen$^\ddagger$ retains Close on T1 yet loses Lift/Place, while \ourdecoder$^\dagger$ and \ourprefix restore completion without stored demonstrations.
  Place denotes full task completion, Mean averages Place across T1--T3, \pact is native execution, and \pidm reads decoded imagined futures.}
  \begin{tabular}{@{}l rrr rrr rrr r@{}}
  \toprule
  & \multicolumn{3}{c}{T1 (purple block)} & \multicolumn{3}{c}{T2 (yellow block)} & \multicolumn{3}{c}{T3 (green block)} & \\
  \cmidrule(lr){2-4}
  \cmidrule(lr){5-7}
  \cmidrule(lr){8-10}
  Method & Close & Lift & Place & Close & Lift & Place & Close & Lift & Place & Mean \\
  \midrule
  ReGen$^\ddagger$, \pact & 100 & 0 & 0 & 80 & 60 & 60 & 60 & 50 & 50 & 36.7 \\
  \rowcolor{oursbg}\ourdecoder$^\dagger$, \pidm & 100 & 90 & 70 & 100 & 100 & 90 & 80 & 70 & 50 & 70.0 \\
  \rowcolor{oursbg}\ourprefix, \pact & 100 & 90 & 80 & 90 & 80 & 70 & 80 & 80 & 70 & 73.3 \\
  \bottomrule
  \end{tabular}
  \label{tab:real}
\end{table*}

\begin{figure}[t]
  \centering
  \includegraphics{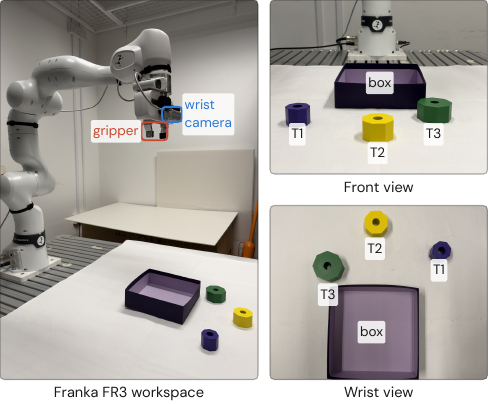}
  \caption{\textbf{Real-robot setup.} Left: the Franka FR3 arm and workspace.
  Right: approximate viewpoints of the front camera (top) and wrist camera (bottom), showing the target blocks for T1 (purple), T2 (yellow) and T3 (green) beside the box; all three blocks are present in every scene.}
  \label{fig:real_setup}
\end{figure}

\paragraph{Setup}
We replicate the continual learning protocol of Sec.~3.1 on a physical 7-DoF Franka Research 3 (FR3) arm\footnote{\url{https://franka.de/franka-research-3}} with a parallel-jaw gripper, observed by a static front camera and a wrist-mounted camera (\cref{fig:real_setup}).
The robot sequentially learns three pick-and-place tasks on a shared workspace containing a black box and all three target blocks: placing the purple block (T1), yellow block (T2), and green block (T3), prompted via ``\emph{put the $\langle\text{colour}\rangle$ block in the box}''.
Because all three blocks remain present in every scene and share the same manipulation primitive, only language conditioning distinguishes the tasks.
We collect up to 20 GELLO teleoperation demonstrations~\citep{wu2024gello} per task (averaging 224 control steps, or roughly 15\,s) and discard all demonstrations from prior stages.

\paragraph{Task Design}
The three tasks deliberately share one scene, one object set and one grasp-and-place primitive, differing only in the instructed target colour.
This mirrors LIBERO-Goal, whose tasks also share a workspace, and isolates language-conditioned access failure: any degradation on an earlier task cannot be attributed to unseen scenes or missing objects, only to the policy failing to execute the old skill from its instruction.
At the same time, sharing a single pick-and-place primitive does not make the sequence trivial for continual learning, while testing forgetting across distinct motion primitives (such as pushing, opening, or pouring) and novel scenes remains a natural extension for future work.

\paragraph{Training and Deployment}
Actions specify seven relative joint targets plus gripper width, while proprioception records seven joint angles and two finger positions.
All three methods start from a shared base WAM trained on T1 for 3000 iterations.
ReGen$^\ddagger$ and \ourdecoder$^\dagger$ continually fine-tune this WAM for 3000 iterations per subsequent stage using ReGen-style replay (\cref{sec:impl_supp}), with \ourdecoder$^\dagger$ reading the weight-averaged chain via a full jitter-trained decoder per task (early-stopped on 3 held-out demonstrations), whereas \ourprefix keeps the base WAM frozen and trains one prefix per later task for 2000 iterations.
Action chunks execute at 15\,Hz, pausing for inference between chunks (about 8 control steps per second overall).
Each trial is capped at 600 control steps (about 75\,s), with 10 scored trials per method and task.

\paragraph{Evaluation Metrics}
Following \citet{zhao2023act}, we decompose execution after training on T3 into three sequential milestones: Close (gripper closes within 3.5\,cm of the target block), Lift (gripper rises at least 5\,cm while closed), and Place (block rests inside the box, defining full task success).
Close and Lift are computed from joint logs without tactile force sensing; varying thresholds across 2.5 to 4.5\,cm for Close and 3 to 8\,cm for Lift shifts counts by at most 3 and 1 trials, respectively.
To summarise overall post-stage-3 retention, we report the unweighted mean of Place across T1, T2, and T3 (30 trials per method).

\begin{figure*}[t]
  \centering
  \includegraphics{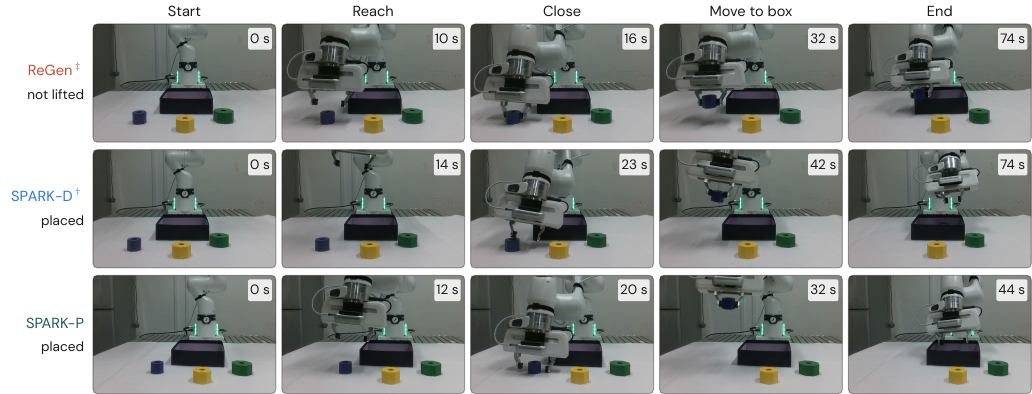}
  \caption{\textbf{Real-robot rollouts on T1.} Front-camera frames of the first scored T1 trial of each method after training on T3, annotated with elapsed trial time.
  ReGen$^\ddagger$ still locates and closes on the purple block (10--16\,s) but drags it along the table rather than lifting it (32--74\,s), whereas \ourdecoder$^\dagger$ and \ourprefix restore the lift and place the block in the box.}
  \label{fig:real_strip}
\end{figure*}

\paragraph{Results}
As shown in \cref{tab:real}, even though T2 and T3 rehearse the same pick-and-place primitive, ReGen$^\ddagger$ completely loses T1 task completion (0\,\% Place) while still succeeding on T2 (60\,\%) and T3 (50\,\%).
Crucially, ReGen$^\ddagger$ still reaches and closes on the purple block in every T1 trial (100\,\% Close) before failing to lift it (0\,\% Lift), indicating that target localisation survives even after native grasp-and-lift execution fails.
\Cref{fig:real_strip} illustrates a typical T1 trial, where the closed gripper drags the purple block along the table towards the box without lifting it.
Both \ourmethod variants restore physical execution without stored demonstrations: \ourdecoder$^\dagger$ raises T1 Place to 70\,\% and reaches 70.0\,\% mean success across tasks, while \ourprefix preserves 80\,\% on T1 and achieves the most balanced performance at 73.3\,\% mean success.
Remaining errors in \ourdecoder$^\dagger$ stem from closed-loop decoder dynamics (faster motions, repeated gripper toggling, and occasional empty-gripper transits on T3).
Given 10 trials per task, gaps of 10 to 20 points reflect one or two trials.
As on LIBERO, the native action forgets only part of the old skill, keeping the reach and grasp while losing the lift, and both \ourmethod interfaces restore task completion without stored demonstrations; since \ourdecoder$^\dagger$ does so by reading the imagined future, this future still carries the lost motion.

\begin{figure*}[t]
  \centering
  \includegraphics{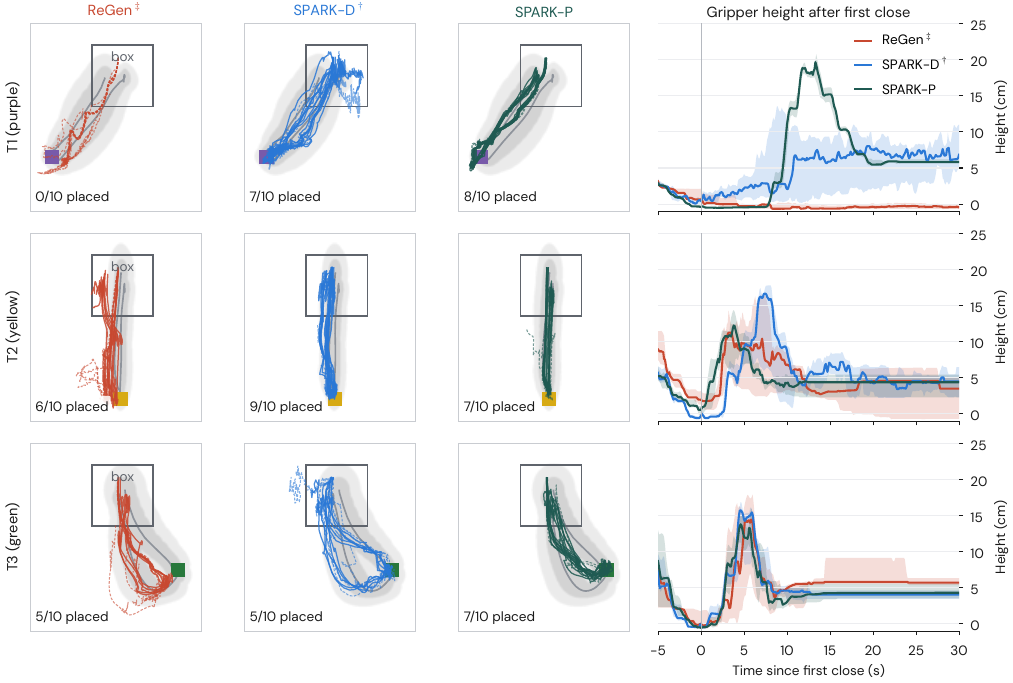}
  \caption{\textbf{Gripper paths of all scored trials.} Left: top-down fingertip paths of the 10 scored trials per method and task (solid: placed; dashed: failed) over the human demonstrations of the task (grey line: mean path; shading: 1 and 2 standard deviations, with the demonstrations aligned at grasp and release), with the target block (filled square) and the box (outline).
  Right: median and interquartile range of the fingertip height over the 10 trials, from the first gripper close.
  Paths are computed by forward kinematics from the measured joint angles.}
  \label{fig:real_paths}
\end{figure*}

\paragraph{Gripper Paths}
\Cref{fig:real_paths} overlays the fingertip paths of all 90 scored trials on the human demonstrations.
On T2 and T3, the placed trials of all three methods follow the demonstrated path from the target block to the box.
On T1, ReGen$^\ddagger$ still reaches the purple block and moves towards the box along the demonstrated path (0/10 placed), but after closing its fingertip stays within about 2\,cm of the table in 9 of 10 trials, so the grasp survives while the lift is lost.
Both \ourmethod interfaces restore the lift: \ourprefix closes once and raises the block to about 20\,cm (8/10 placed), whereas \ourdecoder$^\dagger$ lifts to a similar height but with wider spread and a median of 8 gripper closes per trial (7/10 placed), the closed-loop decoder dynamics noted above.

\paragraph{Videos}
The supplementary archive includes \texttt{real\_robot.mp4} (see the archive README for start times), playing the first three consecutive scored trials of ReGen$^\ddagger$, \ourdecoder$^\dagger$ and \ourprefix side by side at 4$\times$ speed for T1, T2 and T3 in sequence.
Front-camera views display ReGen$^\ddagger$ (top left, orange), \ourdecoder$^\dagger$ (top right, blue) and \ourprefix (bottom left, green), annotated with task instruction, elapsed robot time, and trial outcome.
The bottom-right panel overlays top-down gripper trajectories and height traces, matching the static summary in \cref{fig:real_paths}.

\section{Limitations}
\label{sec:limitations}

By stabilising either side of the representation-readout interface, \ourdecoder and \ourprefix largely eliminate catastrophic forgetting in continual WAMs without storing past demonstrations or querying a simulator, offering a lightweight blueprint for data-free skill accumulation.
Within this scope, a few natural boundaries remain: our empirical diagnosis focuses on Cosmos-Policy, a representative continuous latent-diffusion WAM, evaluated primarily on LIBERO suites alongside a three-task physical Franka chain 
, leaving discrete-token autoregressive WAMs and longer real-world sequences with richer contact dynamics to future work.
On the methodological side, both \ourdecoder and \ourprefix assume discrete task boundaries and select task-specific heads or prefixes via language instructions; while nearest-neighbour embedding retrieval successfully routes our tested paraphrases, open-vocabulary instructions and continuous task mixtures remain untested.
Finally, isolating each new skill in dedicated task-specific parameters scales linearly with the number of tasks and prevents positive forward transfer across newly acquired skills; because our primary aim here is to dissect forgetting in continual WAMs, enabling compositional knowledge sharing across tasks is left to future work.


\end{document}